%% file: main.tex
\documentclass[11pt]{article}
\usepackage[preprint]{acl}
\usepackage{times,latexsym}
\usepackage[T1]{fontenc}
\ifdefined\XeTeXversion\else\usepackage[utf8]{inputenc}\fi
\usepackage{microtype,inconsolata}
\usepackage{graphicx,booktabs,array}
\usepackage{amsmath,amssymb}
\newcommand{\norm}[1]{\left\lVert #1\right\rVert}
\title{Recovering Pruned MoEs by Adapting Expert Outputs}
\author{%
  \small
  \setlength{\tabcolsep}{5pt}%
  \begin{tabular}{cccc}
    Fufang Wen & Xiaoyu Dong & Yujie Chen & Zheng Fang \\
    \mdseries\footnotesize\texttt{fw2325@columbia.edu} & \mdseries\footnotesize\texttt{dongxiaoyu7313@gmail.com} & \mdseries\footnotesize\texttt{yujie.chen11@outlook.com} & \mdseries\footnotesize\texttt{26127113@connect.polyu.hk} \\
    [1.2ex]
    Guanlin Li & Chenbo Zeng & Haotong Qin$^{*}$ & \\
    \mdseries\footnotesize\texttt{guanlin001@e.ntu.edu.sg} & \mdseries\footnotesize\texttt{magical.zeng@gmail.com} & \mdseries\footnotesize\texttt{haotong.qin@polyu.edu.hk} & \\
  \end{tabular}
  \\
  [0.6ex]
  \mdseries\footnotesize $^{*}$Corresponding author.}
\begin{document}
\hypersetup{pdftitle={Recovering Pruned MoEs by Adapting Expert Outputs}}
\maketitle

\begin{abstract}
Pruning experts reduces the memory footprint of mixture-of-experts language models but can sharply reduce arithmetic accuracy. We study where to allocate a fixed recovery budget. Training one vector per retained expert matches the router's parameter count. We use next-token knowledge distillation (KD) to learn channel scales or rank-one corrections and merge them into the expert weights before inference. With learning rates tuned separately, both expert output updates outperform router-only distillation (Router KD) in every paired run on GSM8K and SVAMP across three heavily pruned models. On OLMoE, Rank-one KD gains 20.9 percentage points over Router KD on held-out GSM8K questions. For arithmetic recovery, we recommend Channel KD on Qwen3 for its simplicity and parameter-matched low-rank adaptation (Matched LoRA) on OLMoE for higher accuracy. Transfer beyond arithmetic depends on the model, task and learning rate.
\end{abstract}

\section{Introduction}

Expert pruning reduces the memory required by mixture-of-experts (MoE) language models by removing feed-forward networks \citep{shazeer2017moe,fedus2022switch,lasby2026reap}. Router-only knowledge distillation (Router KD) changes which retained experts a token uses and how much each contributes \citep{hyeon2026router}. We test whether adapting expert outputs recovers more accuracy at the same parameter budget.

\begin{figure}[t]
\centering
\includegraphics[width=\columnwidth]{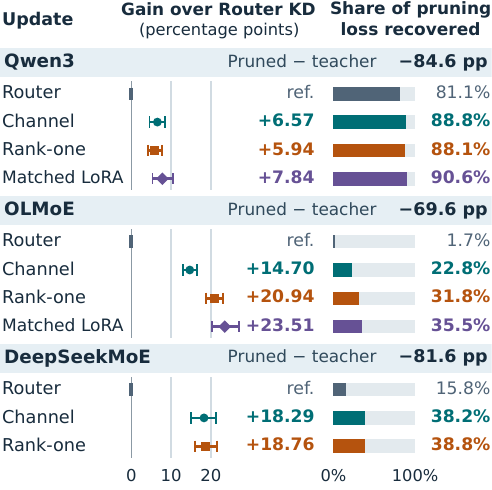}
\caption{GSM8K holdout. Points give gains over Router KD with paired 95\% confidence intervals. Bars show the share of the teacher-to-pruned accuracy loss recovered. Each gain uses a seed-matched baseline.}
\label{fig:gains}
\end{figure}

Consider an expert that contributes too much to one output coordinate and too little to another. Changing its routing weight scales both together. Channel KD adjusts the coordinates independently. Rank-one KD adds an input-dependent correction. Each method trains one vector of the same width as a router row.

Our study makes three contributions.
\begin{enumerate}
\item We compare update locations at a fixed budget and objective (Sections~\ref{sec:routing}--\ref{sec:recovery}). Both expert output updates outperform Router KD on arithmetic across three model families (Section~\ref{sec:matched-budget}).
\item We distinguish gains over Router KD from recovery of the original pruning loss. Rank-one KD gains more over Router KD on OLMoE than on Qwen3, yet restores a smaller share of OLMoE's lost accuracy (Figure~\ref{fig:gains}). We examine how the retained subset affects recovery.
\item We show how reconstruction error can misrank updates, separate accuracy gains by completion status and test transfer beyond arithmetic (Sections~\ref{sec:objectives}--\ref{sec:transfer}).
\end{enumerate}

\section{Recovery with a Fixed Expert Subset}
\label{sec:routing}
\subsection{A shared parameter budget}

Each of $L$ MoE layers retains $m$ routed experts. For input $x\in\mathbb R^d$, expert $i$ projects features $h_i(x)\in\mathbb R^f$ to $e_i(x)=W_i h_i(x)$. Router row $r_i$ assigns score $r_i^\top x$. Before residual addition, the routed experts contribute the \emph{branch output}
\begin{equation}
 y(x)=\sum_{i\in S(x)}w_i(x)e_i(x).
 \label{eq:route}
\end{equation}
$S(x)$ indexes the $k$ highest scores. We call these experts \emph{active} for $x$ and the full set left after pruning \emph{retained}. Qwen3 normalizes the active weights to sum to one. OLMoE and DeepSeekMoE use probabilities over all $m$ retained experts. We freeze DeepSeekMoE's shared experts and initial dense layer.

All four methods start from the same retained subset and train $B=Lmd$ parameters. Earlier layers can change the active set even with a frozen router. Tables and figures may omit the KD suffix.

\paragraph{Router KD.}
We train $r_i$ to change selection and mixing weights. The same scalar $w_i(x)$ multiplies all $d$ coordinates of $e_i(x)$.

\paragraph{Channel KD.}
We assign each expert a vector $s_i\in\mathbb R^d$ initialized to ones. Before mixing expert outputs, we apply
\begin{equation}
 e'_i(x)=s_i\odot e_i(x),\quad
 W'_i=\operatorname{diag}(s_i)W_i .
 \label{eq:channel}
\end{equation}
Multiplying the rows of $W_i$ by the learned scales removes the need for a separate operation at inference.

\paragraph{Rank-one KD.}
We fix an input direction $v_i$ and learn an output vector $u_i\in\mathbb R^d$ initialized to zero. The resulting update is
\begin{equation}
 e'_i(x)=e_i(x)+u_i\big(v_i^\top h_i(x)\big).
 \label{eq:rankone}
\end{equation}
In one extra pass we collect $h_i$ on distillation tokens routed to $i$. We take $v_i$ as a leading eigenvector of their uncentered second moment and fold $u_iv_i^\top$ into $W_i$ after training.

\paragraph{Attention KD.}
To test whether gains extend beyond the MoE branch, we add $UV^\top$ to each attention output projection on Qwen3 and OLMoE. We set the rank equal to the number $m$ of retained experts to match $B$. We fix $m$ random orthonormal columns in $V$ and train $U\in\mathbb R^{d\times m}$ from zero.

\begin{table}[t]
\centering\small
\setlength{\tabcolsep}{1pt}
\begin{tabular*}{\columnwidth}{@{\extracolsep{\fill}}lrrr@{}}
\toprule
 & Qwen3 & OLMoE & DeepSeekMoE\\
\midrule
MoE layers & 48 & 16 & 27\\
Routed experts & 128 & 64 & 64\\
Retained / active & 16 / 8 & 16 / 8 & 16 / 6\\
Parameters & 1,572,864 & 524,288 & 884,736\\
Solutions & 466 & 352 & 429\\
\bottomrule
\end{tabular*}
\caption{Routed experts per layer before pruning, trainable parameters $B$ and teacher solutions per model. All use $d=2{,}048$.}
\label{tab:design}
\end{table}

\subsection{Local constraints on expert mixing}
\label{sec:tangent}

For a fixed input and active set, changing mixture weights moves the branch output only within the span of the active expert outputs. Both expert output updates can move it outside this span.

We project the KD gradient at the branch output onto the space of first-order changes each update permits. The accessible fraction $\rho$ is the squared norm of this projection divided by the squared norm of the original gradient. To upper-bound router flexibility, we allow a separate mixture at every token. At initialization on Qwen3, the median $\rho$ over 12 batches is 0.55\% for this relaxed router, 2.57\% for Channel KD and 3.36\% for Rank-one KD. Both expert output updates have higher $\rho$ on every batch on Qwen3 and OLMoE (Appendix~\ref{app:tangent}). This fixed-input analysis cannot predict how changing activations and expert choices affect generation.

\input{recovery_results}

\section{Transfer beyond Arithmetic}
\label{sec:transfer}

\begin{table}[t]
\centering\small
\setlength{\tabcolsep}{1.6pt}
\begin{tabular*}{\columnwidth}{@{\extracolsep{\fill}}lrrr@{}}
\toprule
Method & WikiText-2 $\downarrow$ & HellaSwag $\uparrow$ & PIQA $\uparrow$\\
\midrule
\multicolumn{4}{@{}l}{\emph{Qwen3}}\\
Router KD   & 4.741 & 33.55 & 59.36\\
Channel KD  & \textbf{4.288} & 37.71 & \textbf{63.33}\\
Rank-one KD & 4.323 & \textbf{37.94} & 62.98\\
\midrule
\multicolumn{4}{@{}l}{\emph{OLMoE}}\\
Router KD   & 6.610 & 27.98 & 53.62\\
Channel KD  & 4.721 & 33.85 & 60.80\\
Rank-one KD & \textbf{4.679} & \textbf{34.12} & \textbf{61.51}\\
\midrule
\multicolumn{4}{@{}l}{\emph{Mixtral}}\\
Pruned      & 2.070 & \textbf{81.22} & 81.66\\
Router KD   & 2.068 & 81.14 & \textbf{81.96}\\
Channel KD  & \textbf{2.046} & 80.82 & 81.66\\
Rank-one KD & 2.051 & 80.92 & 81.58\\
\bottomrule
\end{tabular*}
\caption{Transfer after C4 distillation. WikiText-2 reports token loss (nats). HellaSwag and PIQA report accuracy (\%). Bold marks the best mean shown per model. KD averages two data orders excluded from rate selection. Mixtral also includes the unadapted model with five of eight experts.}
\label{tab:mixtral}
\end{table}

The arithmetic advantage of expert output updates does not extend to every pruning regime. On Mixtral-8$\times$7B-Instruct-v0.1 \citep{jiang2024mixtral} with five of eight experts, pruning alone improves GSM8K accuracy by 10.7 points under our zero-shot prompt. All three KD methods then reduce accuracy (Appendix~\ref{app:olmoe}).

To test transfer, we distill on 3,000 C4 documents \citep{raffel2020exploring} using full-vocabulary KL for 375 steps. Each batch contains eight documents. We select rates on 128 separate documents and evaluate two new training orders. Qwen3 and OLMoE retain the same subsets as in the arithmetic comparison.

Both expert output updates lower WikiText-2 loss relative to Router KD on all three models in Table~\ref{tab:mixtral}. On Qwen3 and OLMoE, they also improve HellaSwag and PIQA accuracy. On Mixtral, Router KD leads the three updates on both choice tasks. Reducing mean token loss need not change the relative scores of candidate answers.

\paragraph{Learning rate sensitivity.}
With separate tuning, both expert output updates outperform Router KD on four likelihood benchmarks and two choice tasks per model on Qwen3 and OLMoE (Table~\ref{tab:transfer}). At a shared rate of $5\times10^{-5}$ on the tuning run, Rank-one KD leads in all 12 comparisons and Channel KD in one. Both models select $10^{-2}$, the highest Channel KD rate tested. On Qwen3 the WikiText-2 ranking also changes when C4 training follows the arithmetic protocol (Table~\ref{tab:corpus}).

\section{Related Work}
\paragraph{Expert selection and recovery.}
Pruning methods rank contributions \citep{lasby2026reap}, search over subsets \citep{liu2024eep}, merge experts \citep{li2024mcsmoe} or redistribute work \citep{yao2026conmoe}. Given a retained subset, OptEP reconstructs branch outputs \citep{markovicvoronov2026optep} and MoRA approximates removed experts \citep{sun2026mora}. We compare their recovery stages on a common subset to separate the choice of update from the choice of experts.

\paragraph{Distillation after pruning.}
MoE-Pruner uses teacher supervision for recovery \citep{xie2024moepruner}. \citet{hyeon2026beyond,hyeon2026router} study router calibration and the cost of adapting more weights. We use the same top-64 targets for their router-only update and our output updates.

\paragraph{Parameter-efficient adaptation.}
Activation scaling \citep{liu2022ia3} and low-rank adaptation with a fixed factor \citep{zhang2023lorafa} let us match the router budget exactly. Building on post-pruning scale fitting \citep{kwon2022fast} and local reconstruction for sparse attention \citep{hoshi2026counter}, we also vary the objective for the same scales.

\section{Discussion}

\subsection{Routing constraints and residual errors}
\label{sec:mass}

OLMoE illustrates why a large gain over Router KD can coexist with low absolute accuracy. Its router uses the eight largest probabilities without renormalizing. With 16 retained experts these sum to at least $8/16$. The teacher falls below this floor at 85.4\% of 197,568 layer--position pairs, measured at the final prompt token and all reference answer tokens on 128 development examples (Appendix~\ref{sec:recovery-protocol}). Router KD cannot reproduce that total weight. Expert output updates can attenuate individual coordinates. Retaining 32 experts lowers the floor to $8/32$ and expands the set of available outputs.

A learned scale per layer improves Router KD by 8.86 holdout points on DeepSeekMoE (Appendix~\ref{app:olmoe}). The weight constraint cannot explain the Qwen3 gains because Qwen3 normalizes selected weights before and after pruning.

\paragraph{Output direction.}
On Qwen3, even changing the active experts only redistributes weight among retained outputs at a fixed input. Across three layers, 63.88\% of the squared teacher--student difference at the final prompt token lies outside the directions attainable by such redistribution before recovery (Table~\ref{tab:learned-span}).

\paragraph{Persistent errors.}
All three teachers solve 680 questions that all three pruned models miss. After three runs each of Channel and Rank-one KD, 16 remain incorrect in all six responses on Qwen3, 280 on OLMoE and 195 on DeepSeekMoE (Table~\ref{tab:persistent}). For 216 of the 280 OLMoE errors, all six responses finish.

On OLMoE and DeepSeekMoE, persistent errors are more frequent on problems with more calculations, even among completed responses (Appendix~\ref{sec:recovery-protocol}). For example, in two Channel KD runs OLMoE correctly obtains the hours per worker in two groups but adds $8+10$ instead of weighting by group size, $5\times8+3\times10$. Qwen3 solves this problem in all six runs.

\subsection{Choosing an update for deployment}
\label{sec:prediction}

Channel KD and Matched LoRA require no feature collection. Rank-one KD requires an extra pass and an eigendecomposition per expert, costing 43 CPU minutes per Qwen3 subset. The directions can be reused across runs. Merged Channel and Rank-one KD models decode within 4\% of the pruned model's throughput on a shared V100 (Appendix~\ref{sec:recovery-protocol}).

The relaxed router captures more gradient energy per direction in 69 of 72 comparisons, but output updates offer more directions (Appendix~\ref{app:tangent}). Attention KD permits the largest first-order loss decrease relative to the relaxed router (Table~\ref{tab:tangent}) yet trails Rank-one KD on both models in the paired GSM8K comparison (Table~\ref{tab:channels}B).

\section{Conclusion}

At equal parameter budgets with separate rate tuning, Channel and Rank-one KD outperform Router KD on both arithmetic tasks across three models. We recommend Channel KD for simplicity on Qwen3 and Matched LoRA for accuracy on OLMoE. When memory permits, retaining more experts can improve recovery even at a fixed training budget. We recommend selecting the subset and update jointly using held-out generation on the target task.

\label{sec:mainend}
\clearpage

\section*{Limitations}
We evaluate instruction-tuned models with greedy decoding and a single Mixtral prompt template. Arithmetic distillation conditions on the teacher's previous tokens, whereas the student generates its own prefixes at evaluation. Model size, routing normalization, pruning fraction and teacher quality vary across architectures. The OLMoE retention comparison holds trainable parameters fixed but changes model memory, trainable coordinates and the input directions used by Rank-one KD. The joint controls test one even split and two larger updates. They reuse component learning rates. Stage comparisons with OptEP and MoRA exclude their subset selection procedures.

We added controls after inspecting initial results. CIs condition on selected rates, bases and subsets. Extended grids reuse development data. Arithmetic comparisons use three to five runs unless noted. C4 uses two new permutations and one shard per split. Numeric accuracy does not measure the validity of intermediate steps. Conditioning on completion changes the questions being compared.

\section*{Ethical Considerations}
Pruning can induce repetition and incorrect answers. Numerical applications require separate validation. Original licenses govern the public models and datasets. The supplement excludes question text, generations and weights.

\paragraph{AI assistance.}
OpenAI Codex assisted with experimental design, code, numerical checks and writing.

\bibliography{acl_natbib}
\clearpage
\appendix
\input{recovery_protocol}

\input{subset_appendix}
\input{olmoe_appendix}
\input{objective_appendix}
\input{routing_appendix}
\input{tangent_appendix}
\end{document}

%% file: recovery_results.tex
\begin{table*}[t]
\centering\small
\setlength{\tabcolsep}{1.7pt}
\begin{tabular*}{\textwidth}{@{\extracolsep{\fill}}llrrrcrrrc@{}}
\toprule
\multicolumn{2}{@{}l}{\textbf{A.\ Main comparison}} & \multicolumn{4}{c}{GSM8K holdout (1,276 questions)} & \multicolumn{4}{c}{SVAMP (457 questions)}\\
\cmidrule(lr){3-6}\cmidrule(l){7-10}
Model & Method & Acc. & Strict & Trunc. & $\Delta$Acc. [95\% CI] & Acc. & Strict & Trunc. & $\Delta$Acc. [95\% CI]\\
\midrule
Qwen3 & Teacher & 90.13 & 89.81 & 1.72 &  & 92.78 & 92.56 & 1.53 & \\
(5 paired runs) & Pruned & 5.56 & 2.98 & 92.79 &  & 13.35 & 7.88 & 86.87 & \\
 & Router KD & 74.12 & 73.71 & 9.00 &  & 81.62 & 80.96 & 8.05 & \\
 & Channel KD & \textbf{80.69} & \textbf{80.60} & 2.18 & $+6.57$ [4.59, 8.59] & \textbf{88.58} & \textbf{88.40} & 2.71 & $+6.96$ [4.16, 9.89]\\
 & Rank-one KD & 80.06 & 79.92 & 3.32 & $+5.94$ [4.14, 7.76] & 87.13 & 86.91 & 3.15 & $+5.51$ [3.02, 8.10]\\
\midrule
OLMoE & Teacher & 70.53 & 70.53 & 0.31 &  & 68.49 & 68.49 & 0.66 & \\
(5 paired runs) & Pruned & 0.94 & 0.31 & 53.84 &  & 2.84 & 1.53 & 42.01 & \\
 & Router KD & 2.13 & 1.46 & 39.59 &  & 5.60 & 4.46 & 23.46 & \\
 & Channel KD & 16.83 & 16.77 & 2.46 & $+14.70$ [12.98, 16.47] & 34.44 & 34.44 & 1.31 & $+28.84$ [24.99, 32.69]\\
 & Rank-one KD & \textbf{23.07} & \textbf{22.93} & 6.05 & $+20.94$ [18.78, 23.07] & \textbf{39.08} & \textbf{38.86} & 4.03 & $+33.48$ [29.54, 37.46]\\
\midrule
DeepSeekMoE & Teacher & 82.68 & 82.68 & 0.16 &  & 70.46 & 70.46 & 0.00 & \\
(3 paired runs) & Pruned & 1.10 & 0.24 & 74.14 &  & 1.97 & 0.22 & 66.30 & \\
 & Router KD & 13.98 & 13.45 & 21.73 &  & 32.82 & 31.95 & 9.85 & \\
 & Channel KD & 32.26 & 32.26 & 2.01 & $+18.29$ [15.13, 21.32] & \textbf{47.85} & \textbf{47.85} & 0.88 & $+15.03$ [10.87, 19.18]\\
 & Rank-one KD & \textbf{32.73} & \textbf{32.63} & 4.10 & $+18.76$ [16.01, 21.66] & 47.19 & 47.12 & 1.68 & $+14.37$ [7.44, 20.64]\\
\bottomrule
\end{tabular*}
\par\medskip
\begin{minipage}[t]{.565\textwidth}
\begin{tabular*}{\linewidth}{@{\extracolsep{\fill}}lrrrr@{}}
\toprule
\multicolumn{5}{@{}l}{\textbf{B.\ Equal budget $B$, three paired runs}}\\
\midrule
 & \multicolumn{2}{c}{Qwen3} & \multicolumn{2}{c}{OLMoE}\\
\cmidrule(lr){2-3}\cmidrule(l){4-5}
Method & GSM8K & SVAMP & GSM8K & SVAMP\\
\midrule
Router KD & 74.32 & 80.16 & 2.14 & 5.98\\
Attention KD & 78.76 & 86.29 & 17.58 & 34.21\\
Channel KD & 80.75 & 88.18 & 16.95 & 35.01\\
Rank-one KD & 79.91 & 86.29 & 22.81 & 39.17\\
Matched LoRA & \textbf{82.16} & \textbf{89.35} & \textbf{25.65} & \textbf{45.00}\\
\bottomrule
\end{tabular*}
\end{minipage}\hfill
\begin{minipage}[t]{.405\textwidth}
\begin{tabular*}{\linewidth}{@{\extracolsep{\fill}}lrr@{}}
\toprule
\multicolumn{3}{@{}l}{\textbf{C.\ Qwen3 recovery stages}}\\
\midrule
\multicolumn{3}{@{}l}{\emph{Common subset, one fit per method}}\\
\cmidrule{1-3}
Method & GSM8K & SVAMP\\
\midrule
Pruned & 5.56 & 13.35\\
MoRA & 6.66 & 13.13\\
OptEP & 76.25 & 84.25\\
Router KD & 75.39 & 82.06\\
Channel KD & \textbf{80.72} & \textbf{87.75}\\
\bottomrule
\end{tabular*}
\end{minipage}
\caption{Arithmetic accuracy (\%) with 16 experts per layer selected by Sum. $\Delta$Acc.\ is the gain over Router KD in points. Bold marks the highest student accuracy per panel. Budgets vary in C.}
\label{tab:channels}
\end{table*}

\section{Experimental Design}
\label{sec:recovery}

\subsection{Pruning and data}

We compare Qwen3-30B-A3B-Instruct-2507 \citep{yang2025qwen3,qwen2025instructweights} and OLMoE-1B-7B-0125-Instruct \citep{muennighoff2024olmoe}, then replicate the comparison on DeepSeek-MoE-16B-Chat \citep{dai2024deepseekmoe}. We retain 16 routed experts per layer (Table~\ref{tab:design}). Matching Qwen3's removal fraction on OLMoE would activate every retained expert.

We rank experts by their contributions on 512 GSM8K training questions with reference solutions \citep{cobbe2021gsm8k}. Each activation contributes the expert's output norm multiplied by its routing weight. Our default rule, \emph{Sum}, adds these contributions. An alternative, \emph{Mean}, divides the sum by the expert's activation count \citep[Eq.~9]{lasby2026reap}. Thus Sum rewards frequent use even at the same average contribution. All recovery methods use the same subset within each comparison.

Each teacher answers 512 separate training questions. We retain correct solutions that finish before the token limit. A training run samples two solutions per step for 1,200 steps. Each seed fixes the sequence of solution pairs across methods.

\subsection{Training objectives}

\paragraph{Next-token distillation.}
At each answer position $t\in A_b$ of solution $b$, both models receive the same teacher prefix. We renormalize their distributions over the teacher's top 64 tokens and average the Kullback--Leibler divergence between teacher $P$ and student $Q$.
\begin{equation}
 \mathcal L_{\rm KD}(b)=\frac{1}{|A_b|}\sum_{t\in A_b}
 D_{\rm KL}(P_{bt}\Vert Q_{bt}).
 \label{eq:distill}
\end{equation}
We give the two solutions in each step equal weight. This adapts full-vocabulary Router KD \citep{hyeon2026router} to a common answer mask and token support.

\paragraph{Layer reconstruction.}
For Qwen3 we also train the same scales by matching teacher and student branch outputs $T_{b\ell}$ and $S_{b\ell}$ at answer positions before residual addition.
\begin{equation}
 \mathcal L_{\rm rec}(b)=\frac1L\sum_{\ell=1}^L
 \frac{\norm{S_{b\ell}-T_{b\ell}}_F^2}{\norm{T_{b\ell}}_F^2}.
 \label{eq:rec}
\end{equation}
In \emph{Channel reconstruction} (Channel recon.\ in tables and figures), the teacher and student each propagate their own hidden states. We train the scales in all layers jointly, so losses at later layers also update earlier scales.

\paragraph{Optimization.}
We test three constant AdamW learning rates per KD method with seed 42. We reuse the rate with highest accuracy on 128 development questions, breaking ties in favor of the lower rate (Appendix~\ref{sec:recovery-protocol}). This equalizes search budgets across parameterizations.

\begin{table*}[t]
\centering\small
\setlength{\tabcolsep}{1.6pt}
\begin{tabular*}{\textwidth}{@{\extracolsep{\fill}}llrrrrr@{}}
\toprule
& & \multicolumn{2}{c}{Router budget $B$} & \multicolumn{2}{c}{Double budget $2B$} & $Lm(d+f)$\\
\cmidrule(lr){3-4}\cmidrule(lr){5-6}\cmidrule(l){7-7}
Model & Test & Split R+C & Matched LoRA & Router + Channel & Router + Rank-one & Standard LoRA\\
\midrule
Qwen3 & GSM8K & 80.17 & \textbf{82.16} & 81.40 & 80.17 & 82.08\\
 & SVAMP & 88.55 & \textbf{89.35} & 87.67 & 87.24 & 89.50\\
OLMoE & GSM8K & 14.79 & \textbf{25.65} & 21.76 & 27.77 & 28.08\\
 & SVAMP & 31.73 & \textbf{45.00} & 37.27 & 46.97 & 46.97\\
\bottomrule
\end{tabular*}
\caption{Accuracy (\%) on the three runs in Table~\ref{tab:channels}B. Split R+C divides $B$ equally between Router and Channel KD. At $2B$, each component receives $B$ parameters. Bold marks the best result within $B$.}
\label{tab:factors}
\end{table*}

\subsection{Evaluation and paired comparisons}

We evaluate 1,276 held-out GSM8K training questions and 457 SVAMP problems after overlap filtering \citep{patel2021svamp}. We report the official GSM8K test separately. Our earlier study of dynamic expert selection versus static REAP included 758 of its 1,319 questions in the calibration pool. We added two Qwen3 test runs after inspecting the first.

We decode greedily for up to 1,024 tokens on GSM8K and 2,048 on SVAMP. Accuracy (Acc.) scores the last number on every question. Strict accuracy counts all truncated responses as errors. Trunc.\ gives the percentage reaching the limit. We report accuracy differences in percentage points, abbreviated as points.

Table~\ref{tab:channels}A uses five paired runs on Qwen3 and OLMoE and three on DeepSeekMoE, including seed 42 for rate selection. Controls use seeds 42, 1001 and 2001 unless noted. We evaluate each teacher and pruned model once.

We compute gains before rounding, pairing methods by question and run. Unless specified, pointwise 95\% confidence intervals (CIs) use 100,000 bootstrap replicates. Each resamples questions and runs independently at fixed subsets and rates (Appendix~\ref{sec:recovery-protocol}, \citealt{dror2018testing}).

\section{Recovery at the Router Budget}
\label{sec:matched-budget}

\subsection{Expert output updates versus Router KD}

Channel and Rank-one KD outperform Router KD in every paired run on both arithmetic tasks (Table~\ref{tab:channels}A). Mean gains range from 5.51 to 33.48 points. All twelve gains remain positive under strict scoring, and the Bonferroni-adjusted CIs for the primary score exclude zero (Appendix~\ref{sec:recovery-protocol}).

\paragraph{Absolute recovery.}
For teacher, pruned and adapted accuracies $t,p,a$, the fraction of lost accuracy recovered is $(a-p)/(t-p)$ when $t>p$. On the GSM8K holdout, Router KD already recovers 81.1\% of Qwen3's loss but only 1.7\% of OLMoE's. Rank-one KD raises these shares to 88.1\% and 31.8\% (Figure~\ref{fig:gains}). OLMoE offers more room to improve over Router KD but remains further below its teacher.

\paragraph{Other recovery methods.}
Table~\ref{tab:channels}B compares five methods at budget $B$ on three paired runs. In panel C, Channel KD outperforms OptEP and MoRA on the same Qwen3 subset and 466 solutions. OptEP and both KD methods use seed 42. This comparison varies capacity and objective and excludes subset selection.

\subsection{Testing the router baseline}
\label{sec:routercontrols}

On OLMoE, quadrupling training steps roughly halves the Router KD truncation rate, yet Rank-one KD retains a 19.83-point lead (Table~\ref{tab:routerchecks}). In a separate 1,200-step control, increasing the teacher pool from 352 to 2,048 solutions changes Router KD accuracy from 2.04\% to 2.27\% (seed 42, Appendix~\ref{app:olmoe}).

Fixing expert choices to those of the pruned model during training and decoding still allows Router KD to adjust mixture weights. Both expert output updates retain their lead on Qwen3 and OLMoE (Table~\ref{tab:fixedselection}).

\begin{table}[t]
\centering\small
\setlength{\tabcolsep}{2pt}
\begin{tabular*}{\columnwidth}{@{\extracolsep{\fill}}lrrr@{}}
\toprule
Steps & Router & Rank-one & Gain [95\% CI]\\
\midrule
\multicolumn{4}{@{}l}{\emph{Continuous training, dynamic routing}}\\
1,200 & 1.85 & 23.72 & $+21.87$ [19.44, 24.35]\\
2,400 & 3.32 & 23.51 & $+20.19$ [18.10, 22.31]\\
4,800 & 4.81 & 24.63 & $+19.83$ [17.01, 22.57]\\
\midrule
\multicolumn{4}{@{}l}{\emph{Expert choices fixed by the pruned model}}\\
1,200 & 1.67 & 17.53 & $+15.86$ [13.66, 18.10]\\
\bottomrule
\end{tabular*}
\caption{OLMoE GSM8K holdout accuracy (\%) and gains over Router KD in three paired runs. The dynamic routing runs restart at the selected rates and continue to 4,800 steps.}
\label{tab:routerchecks}
\end{table}

\subsection{Allocating the update budget}
\label{sec:allocation}

\paragraph{Scaling and additive corrections.}
Scaling has little effect near zero. A rank-one update can change a zero coordinate when the projected feature is nonzero. Rank-one KD leads Channel KD in every OLMoE run on both tasks. Their means are similar on Qwen3 and DeepSeekMoE (Table~\ref{tab:rankchannel}). Attention KD also outperforms Router KD on Qwen3 and OLMoE (Table~\ref{tab:channels}B).

\paragraph{Learning both factors.}
Standard rank-one LoRA \citep{hu2022lora} trains all $f$ entries of $v_i$ and all $d$ entries of $u_i$ in Equation~\ref{eq:rankone}. Matched LoRA trains all of $v_i$ and $d-f$ entries of $u_i$, fixing the other $f$ output entries at zero. Both initialize $v_i$ randomly and $u_i$ at zero.

Matched LoRA has the highest mean within $B$ on both models. Its GSM8K gain over Channel KD is 1.41 points $[-0.26,3.08]$ on Qwen3 and 8.70 $[5.17,12.33]$ on OLMoE. On OLMoE, Rank-one KD already achieves much of this gain with a fixed input direction. The comparison also changes initialization, trainable coordinates and learning rate.

\paragraph{Joint updates.}
Splitting $B$ equally between router rows and channel scales gives no consistent improvement over Channel KD (Table~\ref{tab:factors}). With $2B$, adding a full router update to Rank-one KD gains 4.96 points on GSM8K and 7.80 on SVAMP on OLMoE. Both gains are below one point on Qwen3. The fixed-budget results therefore favor allocating $B$ to expert outputs before adding trainable router weights.

\begin{table}[t]
\centering\small
\setlength{\tabcolsep}{1.5pt}
\begin{tabular*}{\columnwidth}{@{\extracolsep{\fill}}lrrrr@{}}
\toprule
Subset & Pruned & Router & Channel & Gain\\
\midrule
Sum 16 & 5.56 & 74.32 & 80.75 & $+6.43$\\
Mean 16 & 13.09 & 67.79 & 72.86 & $+5.07$\\
Sum 24 & 67.95 & 83.44 & 85.16 & $+1.72$\\
Sum 32 & 86.68 & 87.12 & 88.22 & $+1.10$\\
\bottomrule
\end{tabular*}
\caption{Qwen3 GSM8K holdout accuracy (\%), three paired runs. Gain compares Channel KD with Router KD in points. Both budgets grow with the number of retained experts.}
\label{tab:subsets}
\end{table}

\begin{table}[t]
\centering\small
\setlength{\tabcolsep}{1.5pt}
\begin{tabular*}{\columnwidth}{@{\extracolsep{\fill}}lrrrr@{}}
\toprule
& \multicolumn{2}{c}{All 1,276} & \multicolumn{2}{c}{Shared losses}\\
\cmidrule(lr){2-3}\cmidrule(l){4-5}
Retained experts & 16 & 32 & 16 & 32\\
\midrule
Pruned & 0.94 & 50.31 & 0.00 & 0.00\\
Channel KD & 16.95 & 58.57 & 10.69 & \textbf{56.23}\\
Rank-one KD & 22.81 & 61.47 & 14.33 & \textbf{59.63}\\
\midrule
Missed in all six runs & 643 & 189 & 238 & 52\\
\bottomrule
\end{tabular*}
\caption{OLMoE GSM8K holdout accuracy (\%) at 524,288 trainable parameters. Shared losses are 393 questions the teacher solves and both pruned models miss. The last row counts questions missed in three runs of each method.}
\label{tab:olretained}
\end{table}

\subsection{Expert selection and pruning severity}
\label{sec:severity}

\paragraph{Qwen3.}
Retaining more experts leaves fewer errors to correct. From 16 to 32 experts, the number of teacher successes lost to pruning falls from 1,083 to 89 (Table~\ref{tab:subsets}). The Channel KD advantage over Router KD shrinks by 5.33 points (exploratory 99\% CI $[1.93,8.62]$). At 32 experts, Channel KD mainly prevents new errors.

At 16 experts, Mean leads Sum before recovery but trails it after either KD method in every run. A 200-step Channel KD pilot already reveals the reversal on development questions. Matching the fraction of teacher expert calls retained reduces the final Sum--Mean gap to 0.05 points in magnitude for both methods (Appendix~\ref{app:subsets}). This control also changes expert identities. We therefore recommend comparing subsets after a short recovery run.

\paragraph{OLMoE.}
We compare recovery on 393 questions that the teacher answers correctly and both pruned models miss (Table~\ref{tab:olretained}). We retain the top 16 or 32 experts by Sum. At 32 we halve the trainable output coordinates per expert to hold the total fixed. Channel and Rank-one KD each gain over 45 points on these questions (Appendix~\ref{sec:recovery-protocol}). Retaining more experts therefore improves recovery even where neither pruned model initially succeeds, at the cost of more inference memory.

\section{Local Error and Generation Quality}
\label{sec:objectives}

If branch error predicts answer accuracy, it could replace free generation when selecting an update. We test this premise on Qwen3.

\paragraph{Holding the input fixed.}
On 128 independent reference solutions, we record the hidden states of the teacher and both students. We apply each trained branch to the same recorded input at each layer and compare its output with the original teacher output. Substitutions affect only the layer under test.

\begin{table*}[t]
\centering\small
\begin{minipage}[t]{0.465\textwidth}
\centering
\begin{tabular*}{\linewidth}{@{\extracolsep{\fill}}lrr@{}}
\toprule
\multicolumn{3}{@{}l}{\textbf{A.\ Branch error by input source}}\\
\midrule
Input source & Router KD & Channel KD\\
\midrule
Teacher & 0.503 & 0.597\\
Router KD & \textbf{0.998} & 1.091\\
Channel KD & 0.905 & \textbf{0.973}\\
\bottomrule
\end{tabular*}
\end{minipage}\hfill
\begin{minipage}[t]{0.505\textwidth}
\centering
\begin{tabular*}{\linewidth}{@{\extracolsep{\fill}}lrr@{}}
\toprule
\multicolumn{3}{@{}l}{\textbf{B.\ Channel scaling by objective}}\\
\midrule
Metric & Channel recon. & Channel KD\\
\midrule
Branch error $\downarrow$ & \textbf{0.619} & 0.973\\
Full KL (nats) $\downarrow$ & 2.121 & \textbf{0.506}\\
GSM8K (\%) $\uparrow$ & 73.82 & \textbf{80.75}\\
\bottomrule
\end{tabular*}
\end{minipage}
\caption{Qwen3 means over three runs. In A, compare columns within a row to hold the input fixed. Bold entries use each student's own states. In B, both methods train the same scales. Bold marks the better result. Branch error and full-vocabulary KL use 128 reference solutions. GSM8K accuracy uses free generation on the holdout.}
\label{tab:crossed}
\end{table*}

Router KD has lower error than Channel KD for each fixed input source (Table~\ref{tab:crossed}A). The ranking reverses when each student uses its own states. The benefit of the states produced by earlier Channel KD layers outweighs the higher error of the current branch in all three runs.

\paragraph{Changing the objective.}
Channel reconstruction reduces branch error relative to Channel KD but increases next-token KL on every reference solution in all three runs and reduces holdout accuracy (Table~\ref{tab:crossed}B). Squared error penalizes deviations of the same size equally, regardless of direction. The first-order effect of a perturbation $\delta$ on downstream loss also depends on its direction through the inner product $\langle g,\delta\rangle$ with the loss gradient $g$.

\begin{figure}[t]
\centering
\includegraphics[width=\columnwidth]{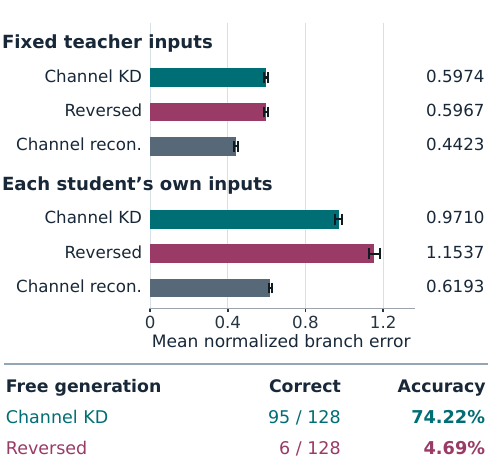}
\caption{Qwen3, seed 42. The upper panel uses one branch error scale for both input sources. Whiskers show pointwise 95\% bootstrap CIs over 128 questions. The lower panel reports answer accuracy on the same questions.}
\label{fig:reversal}
\end{figure}

\paragraph{Reversing the correction.}
Let $s_{ij}$ denote coordinate $j$ of expert $i$'s scale vector $s_i$ in Equation~\ref{eq:channel}. Replacing $s_{ij}$ by $2-s_{ij}$ for all experts reverses the correction to coordinate $j$. At a fixed teacher input, let $\epsilon_j$ denote the teacher output minus the pruned output at coordinate $j$ and $d_j$ the correction. The squared error changes by
\[
 (\epsilon_j+d_j)^2-(\epsilon_j-d_j)^2=4\epsilon_j d_j .
\]
We use training solutions to select roughly half the coordinates per layer so positive and negative changes cancel on average. On the 128 evaluation questions, mean error on teacher inputs changes from 0.5974 to 0.5967, yet correct answers fall from 95 to 6 (Figure~\ref{fig:reversal}). Local error alone thus fails to distinguish corrections with very different effects on generation.

\section{Accuracy Gains by Completion Status}
\label{sec:stopping}

To assess how much of the advantage over Router KD depends on completion, we group question--run pairs by whether both responses finish or at least one reaches the token limit (Table~\ref{tab:stopping}).

\begin{table*}[t]
\centering\small
\setlength{\tabcolsep}{3pt}
\begin{tabular*}{\textwidth}{@{\extracolsep{\fill}}llrrrrc@{}}
\toprule
 & & \multicolumn{3}{c}{Net correct answers} & \multicolumn{2}{c}{Both responses finished}\\
\cmidrule(lr){3-5}\cmidrule(l){6-7}
Model & Update or test & Both finished & Either truncated & Total & Pairs & $\Delta_{\rm both}$ [95\% CI]\\
\midrule
\multicolumn{7}{@{}l}{\emph{Expert output update minus Router KD on the GSM8K holdout, all runs in Table~\ref{tab:channels}A}}\\
Qwen3 & Channel & $+116$ & $+303$ & $+419$ & 5,734 & $+2.02$ [0.35, 3.70]\\
 & Rank-one & $+113$ & $+266$ & $+379$ & 5,687 & $+1.99$ [0.39, 3.60]\\
OLMoE & Channel & $+597$ & $+341$ & $+938$ & 3,764 & $+15.86$ [13.59, 18.26]\\
 & Rank-one & $+859$ & $+477$ & $+1,336$ & 3,656 & $+23.50$ [20.86, 26.19]\\
DeepSeekMoE & Channel & $+531$ & $+169$ & $+700$ & 2,956 & $+17.96$ [13.85, 21.80]\\
 & Rank-one & $+548$ & $+170$ & $+718$ & 2,904 & $+18.87$ [15.65, 22.30]\\
\midrule
\multicolumn{7}{@{}l}{\emph{Rank-one KD minus Channel KD on the GSM8K holdout, five runs}}\\
OLMoE & Rank-one & $+411$ & $-13$ & $+398$ & 5,854 & $+7.02$ [4.96, 9.09]\\
\midrule
\multicolumn{7}{@{}l}{\emph{Channel KD minus Channel reconstruction, three shared runs}}\\
Qwen3 & GSM8K holdout & $-56$ & $+321$ & $+265$ & 3,289 & $-1.70$ [$-3.79$, 0.33]\\
 & GSM8K official & $-53$ & $+369$ & $+316$ & 3,325 & $-1.59$ [$-3.90$, 0.57]\\
 & SVAMP & $+16$ & $+95$ & $+111$ & 1,206 & $+1.33$ [$-0.96$, 3.78]\\
\bottomrule
\end{tabular*}
\caption{Net gains in correct answers by completion status. The conditional accuracy gain $\Delta_{\rm both}$ (points) divides the first count by the number of pairs with two completed responses. We recompute this denominator in each bootstrap sample. The comparison set varies by method.}
\label{tab:stopping}
\end{table*}

\paragraph{Comparison with Router KD.}
Both expert output updates outperform Router KD on completed pairs across all three models. These pairs account for most of the gain on OLMoE and DeepSeekMoE and a minority on Qwen3. On OLMoE they explain the entire Rank-one KD advantage over Channel KD. Conditioning on completion precludes a causal interpretation.

\paragraph{Comparison with reconstruction.}
\label{sec:stages}
Changing the objective on Qwen3 produces a different pattern. Channel KD gains 321 correct holdout answers over Channel reconstruction on pairs involving truncation but loses 56 on completed pairs. Repetition is common at the limit. On the official test, 181 of 186 truncated Channel reconstruction responses end in loops (seed 42, Table~\ref{tab:length}).

\paragraph{Comparison with OptEP and MoRA.}
The same pattern holds for OptEP's sequential expert updates \citep{markovicvoronov2026optep}. Channel KD gains 58 holdout answers over OptEP on pairs involving truncation and loses one on completed pairs. MoRA's affine approximation \citep{sun2026mora} accepts only 118 of 5,376 candidate proxies, limiting its effect on this subset (Table~\ref{tab:channels}C, Appendix~\ref{app:olmoe}).

On the Qwen3 holdout, Channel KD therefore retains its advantage over Router KD among completed pairs. Its lead over Channel reconstruction and OptEP instead comes from pairs involving truncation. These comparisons use different sets of completed responses, since each method can change which questions reach the token limit.

%% file: recovery_protocol.tex
\section{Experimental protocol and statistical analysis}
\label{sec:recovery-protocol}

\subsection{Question sets and training runs}
We split 2,428 distinct GSM8K training questions into pruning (512), teacher generation (512), development (128) and holdout (1,276). None matches an official test item after normalizing case, punctuation and whitespace.

We order SVAMP by the SHA-256 hash of each prefixed question ID. After case and Unicode normalization and number masking, we keep one question per background. We remove matches to GSM8K or earlier items by exact matching and word five-gram Jaccard similarity ($\ge0.80$). Excluding 192 previously used stories leaves 457.

Each run samples two solutions with replacement per step, using random seeds $s$ and $s+1$ for the two streams. We use $s=42,1001,2001$ and pair methods by subset and solution sequence. We truncate at 1,024 tokens and average two gradients. AdamW uses $(0.9,0.95)$, zero weight decay and norm clipping at one.

Qwen3 and OLMoE add seeds 3001 and 4001 at the original rates in Table~\ref{tab:channels}. Excluding seed 42, the smallest holdout gain over Router KD is 6.29 points. Matched LoRA in Figure~\ref{fig:gains} and Attention KD use the first three runs.

\begin{table}[t]
\centering\small
\setlength{\tabcolsep}{3pt}
\begin{tabular*}{\columnwidth}{@{\extracolsep{\fill}}llrc@{}}
\toprule
Model & Test & Gain & 95\% CI\\
\midrule
Qwen3 & GSM8K & $-0.63$ & [$-2.21$, 0.92]\\
 & SVAMP & $-1.44$ & [$-3.50$, 0.53]\\
OLMoE & GSM8K & $+6.24$ & [4.26, 8.23]\\
 & SVAMP & $+4.64$ & [1.27, 8.05]\\
DeepSeekMoE & GSM8K & $+0.47$ & [$-2.38$, 3.24]\\
 & SVAMP & $-0.66$ & [$-7.00$, 5.18]\\
\bottomrule
\end{tabular*}
\caption{Rank-one minus Channel KD in points, with pointwise paired CIs on all runs in Table~\ref{tab:channels}.}
\label{tab:rankchannel}
\end{table}

\begin{table}[t]
\centering\small
\setlength{\tabcolsep}{2pt}
\begin{tabular*}{\columnwidth}{@{\extracolsep{\fill}}lrrrrr@{}}
\toprule
& \multicolumn{3}{c}{Mean accuracy (\%)} & \multicolumn{2}{c}{Never solved}\\
\cmidrule(lr){2-4}\cmidrule(l){5-6}
Model & Router & Channel & Rank-one & Total & Finished\\
\midrule
Qwen3 & 83.38 & 91.08 & 89.46 & 16 & 10\\
OLMoE & 2.40 & 21.62 & 28.24 & 280 & 216\\
DeepSeekMoE & 15.25 & 38.28 & 37.99 & 195 & 159\\
\bottomrule
\end{tabular*}
\caption{GSM8K questions lost by all three models ($n=680$). \emph{Total} counts questions missed in all six Channel and Rank-one runs. \emph{Finished} counts those with six completed responses.}
\label{tab:persistent}
\end{table}

\begin{table}[t]
\centering\small
\setlength{\tabcolsep}{2pt}
\begin{tabular*}{\columnwidth}{@{\extracolsep{\fill}}llrrr@{}}
\toprule
Model & Test & Router & Channel & Rank-one\\
\midrule
Qwen3 & GSM8K & 71.08 & 80.25 & 80.80\\
 & SVAMP & 77.46 & 88.40 & 87.09\\
OLMoE & GSM8K & 1.67 & 9.43 & 17.53\\
 & SVAMP & 2.04 & 20.50 & 31.00\\
\bottomrule
\end{tabular*}
\caption{Accuracy (\%) with fixed expert selection. Qwen3 uses seed 42. OLMoE averages seeds 42, 1001 and 2001. On SVAMP, Rank-one KD gains 28.96 points $[24.95,33.04]$ over Router KD on OLMoE.}
\label{tab:fixedselection}
\end{table}

\paragraph{Fixed selection.}
For Table~\ref{tab:fixedselection}, a frozen copy of the pruned model selects eight experts per layer on the current prefix. Students compute their own mixture weights for these experts.

\paragraph{DeepSeekMoE replication.}
With seeds 42, 1001 and 2001 we use batches of 16 for holdout decoding and eight for SVAMP. On development questions, Router and Rank-one KD solve 9/12/24 and 30/38/37 at $(3,10,30)\times10^{-5}$. Channel KD solves 15/21/40 at $(1,3,10)\times10^{-3}$. We select the maximum in each grid.

\paragraph{Persistent errors.}
Table~\ref{tab:persistent} uses seeds 42, 1001 and 2001. As an exploratory measure of problem complexity, we count the marked calculations in each GSM8K reference solution. Comparing at least four calculations (198 questions) with fewer (482), persistent errors rise by 33.11 points on OLMoE and 27.23 on DeepSeekMoE, versus 0.24 on Qwen3. Restricting to six completed responses gives 34.18, 25.82 and $-1.40$ points. Of 132 persistent errors shared by OLMoE and DeepSeekMoE, Qwen3 completes and solves 77 in all six runs.

\paragraph{Selected weight mass.}
On OLMoE and DeepSeekMoE, the router keeps the top $k$ probabilities over $m$ experts without renormalizing. Their mean is at least the overall mean $1/m$, so $\sum_{i\in S(x)}w_i(x)\ge k/m$.

On 128 development examples we record teacher probabilities at the last prompt token and every reference answer token in each routed layer. The teacher's top-$k$ mass falls below $k/16$ at 168,812 of 197,568 layer--position pairs for OLMoE and 208,861 of 430,056 for DeepSeekMoE. At the last prompt token alone the shares are 56.30\% and 6.86\%, respectively. On fixed OLMoE teacher inputs, mean mass is 0.399 for the teacher, 0.810 after pruning, 0.753 after Router KD and 0.644 with router temperature two.

\begin{table}[t]
\centering\small
\setlength{\tabcolsep}{3.6pt}
\begin{tabular}{@{}lrrr@{}}
\toprule
Learning rate & $3\times10^{-5}$ & $10^{-4}$ & $3\times10^{-4}$\\
\midrule
Router KD & \textbf{91} & 84 & 82\\
Rank-one KD & 90 & 92 & \textbf{94}\\
Attention KD & 79 & 84 & \textbf{92}\\
\midrule
Learning rate & $10^{-3}$ & $3\times10^{-3}$ & $10^{-2}$\\
\midrule
Channel KD & 83 & 89 & \textbf{94}\\
Channel recon. & 62 & \textbf{79} & 0\\
Scalar KD & 34 & 49 & \textbf{52}\\
\bottomrule
\end{tabular}
\caption{Qwen3 correct counts on 128 development questions (Sum, 16 experts). Bold marks selected rates.}
\label{tab:dev}
\end{table}

\subsection{Implementation}
Qwen3 uses a 32\,GB V100, PyTorch 2.5.1, CUDA 12.1 and Transformers 4.51.0 with automatic mixed precision (frozen FP16, trainable FP32). For Attention KD we sample Gaussian matrices on the CPU (seed 20261212). Reduced QR yields fixed bases of size $4{,}096\times16$ on Qwen3 and $2{,}048\times16$ on OLMoE.

\paragraph{Joint and retention controls.}
Joint updates in Table~\ref{tab:factors} retain each component's learning rate in separate AdamW groups with a single global gradient clip. The even split alternates odd and even coordinates by layer and expert, with complementary sets for routing and scaling. Adding Router KD to Rank-one KD on OLMoE yields 95\% CIs of $[2.87,7.03]$ and $[3.94,11.67]$ points for the GSM8K and SVAMP gains.

For Table~\ref{tab:olretained}, the 32-expert runs use the output half of this pattern (1,024 entries per expert), recompute Rank-one directions and reuse the original 352 solutions, rates and seeds. On the 393 shared losses, Channel and Rank-one KD gain 45.55 points $[40.37,50.72]$ and 45.29 points $[40.12,50.38]$, respectively. Of these questions, 194 move from six errors to at least one success and eight change in the opposite direction.

\paragraph{LoRA controls.}
We initialize $u_i=0$ and sample $v_i$ uniformly on $[-1/\sqrt{f},1/\sqrt{f}]$ per entry. Matched output coordinates vary by expert and layer. Both variants select $10^{-3}$ from $\{1,3,10\}\times10^{-4}$. Changing only the input initialization to the Rank-one KD principal direction with seed 42 changes matched holdout accuracy from 82.92\% to 80.80\% on Qwen3 and 24.14\% to 26.41\% on OLMoE.

Qwen3 decoding batches contain 32 holdout, 16 SVAMP or 128 official questions in fixed order. Extended decoding uses 72. We match layouts within contrasts to control rounding effects.

\paragraph{Training cost.}
On shared GPUs, training the original 24 models takes 9.63 GPU hours on Qwen3 and 2.94 on OLMoE, excluding search, preprocessing and evaluation. Peak allocations span 12.77--14.14 and 4.79--5.28\,GiB.

Qwen3 basis estimation takes 43.34 CPU minutes including loading, forward passes and eigendecomposition. We interleave warmed timing trials on a shared V100, replaying eight sequences with 96 prefix and 32 continuation tokens each. Median batch throughput in tokens/s for pruning alone, merged Channel and merged Rank-one is 40.60, 40.14 and 39.29 on Qwen3 and 119.53, 120.51 and 118.85 on OLMoE.

\paragraph{Expanded grids.}
Eight rates from $10^{-5}$ to $3\times10^{-2}$ preserve the Qwen3 Router and Channel optima. Adding $10^{-3}$ changes the Attention selection only.

\begin{table}[t]
\centering\small
\setlength{\tabcolsep}{3.1pt}
\begin{tabular}{@{}lrr@{}}
\toprule
Qwen3 & GSM8K holdout & SVAMP\\
\midrule
Router KD & 962 / 931 / 952 & 375 / 361 / 363\\
Channel KD & 1030 / 1043 / 1018 & 401 / 404 / 404\\
Rank-one KD & 1020 / 1014 / 1025 & 401 / 387 / 395\\
Attention KD & 1016 / 997 / 1002 & 403 / 392 / 388\\
Channel recon. & 933 / 959 / 934 & 386 / 362 / 350\\
Scalar KD & 558 / 557 / 543 & 257 / 261 / 238\\
\bottomrule
\end{tabular}
\caption{Correct counts for seeds 42, 1001 and 2001.}
\label{tab:qwenruns}
\end{table}

\paragraph{One scale per expert.}
Scalar KD ties the coordinates of $s_i$ (768 parameters total). Qwen3 achieves 43.31\% on the holdout and 55.14\% on SVAMP (Table~\ref{tab:qwenruns}). Both granularity and parameter count change.

\subsection{Pairing and multiplicity}
\paragraph{Joint resampling.}
We resample paired runs and questions independently with replacement. For the exploratory retention contrast in Section~\ref{sec:severity}, we subtract paired gain matrices before resampling. The 0.5th and 99.5th percentiles give a pointwise 99\% CI, separate from the primary comparison family.

\paragraph{Question-only resampling.}
For the two Qwen3 official gains in Table~\ref{tab:runs}, 10,000 question resamples give 97.5\% CIs $[5.59,9.12]$ and $[5.81,10.11]$.

\paragraph{Comparison families.}
We use Bonferroni levels $1-0.05/k$ for $k$ contrasts. The sensitivity check for Table~\ref{tab:channels} groups two expert output updates, three models and two benchmarks ($k=12$), keeping both resampling axes. The smallest adjusted lower endpoint is $+1.71$ points. For Qwen3 we group the two official contrasts, two length contrasts and three additional contrasts per benchmark (Channel versus Scalar, Rank-one versus Router or Channel). OLMoE uses 99\% for five secondary contrasts. Run-only CIs use paired differences and Student's $t$ with two degrees of freedom.

\begin{table}[t]
\centering\small
\setlength{\tabcolsep}{4pt}
\begin{tabular}{@{}lrrr@{}}
\toprule
Test contrast & Gain & SD & Run CI\\
\midrule
\multicolumn{4}{@{}l}{Channel KD minus Router KD}\\
Qwen3 holdout & 6.43 & 2.04 & [1.36, 11.49]\\
Qwen3 official & 7.35 & 1.44 & [3.77, 10.94]\\
Qwen3 SVAMP & 8.02 & 2.03 & [2.97, 13.07]\\
OLMoE holdout & 14.81 & 0.83 & [12.75, 16.87]\\
OLMoE SVAMP & 29.03 & 0.46 & [27.90, 30.16]\\
\midrule
\multicolumn{4}{@{}l}{Channel KD minus Channel reconstruction}\\
Qwen3 holdout & 6.92 & 0.59 & [5.46, 8.38]\\
Qwen3 official & 7.99 & 0.64 & [6.38, 9.59]\\
Qwen3 SVAMP & 8.10 & 4.37 & [$-2.76$, 18.95]\\
\bottomrule
\end{tabular}
\caption{Sensitivity to training runs (points). Each 95\% CI uses the three paired differences with the question set held fixed.}
\label{tab:runs}
\end{table}

%% file: subset_appendix.tex
\section{Expert selection and recovery}
\label{app:subsets}

For expert $i$, let $C_i$ be its active calibration positions. Sum uses $a_i=\sum_{t\in C_i}w_i(x_t)\norm{e_i(x_t)}_2$. Mean uses $a_i/|C_i|$ for active experts \citep{lasby2026reap}. Neither selects an inactive expert. Calibration covers 94,184 Qwen3 and 81,654 OLMoE positions. We verify the retained router rows and a sampled row of each output matrix against the original weights.

\subsection{Selection and call coverage}

\begin{figure}[t]
\centering
\includegraphics[width=\columnwidth]{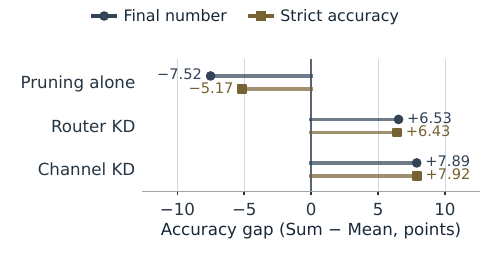}
\caption{Qwen3 holdout accuracy, Sum minus Mean, with 16 experts per layer. The ranking reverses after either update, including under strict scoring.}

\label{fig:subsets}
\end{figure}

\begin{table}[t]
\centering\small
\setlength{\tabcolsep}{3pt}
\begin{tabular}{@{}llrr@{}}
\toprule
Subset & KD & Dev & Holdout\\
\midrule
Mean 16 & Router & 70/\textbf{71}/66 & 857/864/874\\
 & Channel & 80/\textbf{83}/80 & 929/929/931\\
Sum 24 & Router & \textbf{103}/100/94 & 1066/1071/1057\\
 & Channel & 101/102/\textbf{107} & 1078/1099/1083\\
Sum 32 & Router & 107/\textbf{108}/98 & 1118/1110/1107\\
 & Channel & 103/\textbf{104}/102 & 1114/1139/1124\\
\bottomrule
\end{tabular}
\caption{Qwen3 counts in ascending rate order (Table~\ref{tab:dev}) and holdout counts for seeds 42, 1001 and 2001 at the selected rate (bold).}
\label{tab:subsetruns}
\end{table}

For the nested Sum subsets in Table~\ref{tab:subsetruns}, each additional expert per layer adds $Ld$ trainable parameters. We repeat selection on two disjoint samples of 512 calibration questions. Before recovery, Sum trails Mean by 7.13 points on the first sample and 5.41 on the second. Sum then leads by 8.15 and 7.84 points after Router KD and 4.86 and 4.78 after Channel KD. These replications use seed 42 and rates $3\times10^{-5}$ and $10^{-2}$, respectively.

\paragraph{Matching call coverage.}
Call coverage is the fraction of teacher expert activations assigned to retained experts. Sum and Mean share 375 of 768 experts and cover 44.28\% and 24.79\% of calls. In each layer we maximize each rule's score subject to coverage within 0.02 points of the midpoint between the two original values. The new subsets share 608 experts. Their coverages are 34.536\% and 34.531\%, and their initial accuracies are 51.18\% and 32.45\%. The control changes both coverage and expert identities.

After Router KD at $3\times10^{-5}$, mean accuracy over the three common runs is 76.99\% for Sum and 77.04\% for Mean. The difference is $-0.05$ points $[-1.96,1.88]$. Channel KD at $10^{-2}$ yields 81.74\% and 81.69\%, a difference of $+0.05$ points $[-1.65,1.78]$.

\paragraph{Short training runs.}
With seed 42, Sum and Mean solve 7 and 15 of 128 development problems before training and 87 and 82 after 200 Channel steps at $10^{-2}$. Including both coverage-matched subsets, the matched Sum subset leads both before and after short training. Both selection times identify the same subset, whose mean holdout accuracy is 81.62\% on the two remaining full runs. This retrospective comparison uses the original rates for full training.

\subsection{Errors corrected and introduced by recovery}
\label{app:changes}

\begin{table*}[t]
\centering\small
\setlength{\tabcolsep}{3pt}
\begin{tabular*}{\textwidth}{@{\extracolsep{\fill}}lrrrrrrrr@{}}
\toprule
&\multicolumn{4}{c}{Channel KD minus Router KD} & \multicolumn{2}{c}{Router KD} & \multicolumn{2}{c}{Channel KD}\\
\cmidrule(lr){2-5}\cmidrule(lr){6-7}\cmidrule(l){8-9}
Subset & Lost & Retained & Missed & Total & Corrected & New & Corrected & New\\
\midrule
Sum 16 & $+251$ & $+7$ & $-12$ & $+246$ & 2,648 & 16 & 2,889 & 11\\
Mean 16 & $+196$ & $+9$ & $-11$ & $+194$ & \multicolumn{4}{c}{---}\\
Sum 24 & $+50$ & $-4$ & $+20$ & $+66$ & 790 & 197 & 862 & 203\\
Sum 32 & $+4$ & $+35$ & $+3$ & $+42$ & 195 & 178 & 203 & 144\\
\bottomrule
\end{tabular*}
\caption{Net correct answers across 3,828 Qwen3 holdout pairs. Lost and Retained split teacher successes by whether pruning loses the answer. Missed denotes teacher errors. The last columns count errors corrected and introduced relative to pruning alone for Sum subsets.}
\label{tab:partition}
\end{table*}

At 16 experts, Channel KD corrects more errors than Router KD. At 32 it mainly prevents new errors (Table~\ref{tab:partition}). On 938 teacher successes lost under both selection rules, Sum leads Mean by 8.74 points $[5.51,11.98]$ after Router KD and 9.45 $[6.89,12.01]$ after Channel KD.

On 703 of these questions both pruned models reach the token limit. Sum still leads Mean after recovery by 8.44 points $[3.41,13.66]$ for Router KD and 8.82 $[4.69,12.94]$ for Channel KD (pointwise 99\%). Requiring correct and complete answers gives 8.30 and 8.72 points, respectively.

\label{app:reference}

\begin{table*}[t]
\centering\small
\setlength{\tabcolsep}{4.5pt}
\begin{tabular}{@{}lrrrrrrr@{}}
\toprule
& & \multicolumn{2}{c}{Accuracy loss recovered (\%)} & \multicolumn{4}{c}{Questions lost to pruning}\\
\cmidrule(lr){3-4}\cmidrule(l){5-8}
Split & Unpruned & Router & Channel & Count & Router & Channel & Gain [95\% CI]\\
\midrule
Holdout & 90.13 & 81.31 & 88.91 & 1,083 & 77.56 & 85.29 & +7.73 [5.11, 10.43]\\
Official & 90.07 & 78.64 & 87.18 & 1,138 & 75.45 & 83.45 & +8.00 [5.95, 10.05]\\
SVAMP & 92.78 & 84.11 & 94.21 & 365 & 83.01 & 91.96 & +8.95 [5.39, 12.69]\\
\bottomrule
\end{tabular}
\caption{Qwen3, Sum with 16 experts, three runs. The fraction of accuracy lost to pruning that recovery restores includes newly solved questions. The final columns restrict evaluation to teacher successes lost to pruning. Gain compares Channel KD with Router KD on this subset (points).}

\label{tab:teacher_recovery}
\end{table*}

We match prompts, batch sizes, limits and scoring. On the official test the teacher uses standard generation and students use static decoding.

%% file: olmoe_appendix.tex
\section{OLMoE replication and transfer beyond arithmetic}\label{app:olmoe}

\paragraph{Expanded grids.}
Across eight rates, OLMoE Router KD solves at most 5/128 development questions at $10^{-4}$ (seed 42). At $10^{-3}$ all four correct responses reach the limit. A nonfinite gradient stops the $3\times10^{-2}$ run. Channel KD retains $10^{-2}$ (Table~\ref{tab:olmoe-runs}).

\begin{table}[t]
\centering
\small
\setlength{\tabcolsep}{3pt}
\begin{tabular*}{\columnwidth}{@{\extracolsep{\fill}}lrrr@{}}
\toprule
Method & Dev & Rate & GSM8K holdout \\
\midrule
Router KD    & 3/5/3   & $10^{-4}$        & 35/18/29 \\
Channel KD   & 2/7/20  & $10^{-2}$        & 236/203/210 \\
Rank-one KD  & 14/20/27 & $3\times10^{-4}$ & 298/305/270 \\
Attention KD & 1/10/28 & $3\times10^{-4}$ & 237/216/220 \\
\bottomrule
\end{tabular*}

\caption{OLMoE correct counts. Development rates are $(1,3,10)\times10^{-3}$ for Channel and $(3,10,30)\times10^{-5}$ otherwise. Holdout counts follow seeds 42, 1001 and 2001.}

\label{tab:olmoe-runs}
\end{table}

Table~\ref{tab:olmoe-transfer} uses batches of 32 on the holdout (16 for the teacher) and 16 on SVAMP.

\begin{table}[t]
\centering\small
\setlength{\tabcolsep}{2pt}
\begin{tabular*}{\columnwidth}{@{\extracolsep{\fill}}lrrrr@{}}
\toprule
&\multicolumn{2}{c}{GSM8K}&\multicolumn{2}{c}{SVAMP}\\
\cmidrule(lr){2-3}\cmidrule(l){4-5}
Method & Acc. & Share & Acc. & Share\\
\midrule
Teacher & 70.53 & 100.00 & 68.49 & 100.00\\
Pruned & 0.94 & 0.00 & 2.84 & 0.00\\
Router & 2.14 & 1.73 & 5.98 & 4.78\\
Channel & 16.95 & 23.01 & 35.01 & 49.00\\
Rank-one & 22.81 & 31.42 & 39.17 & 55.33\\
Attention & 17.58 & 23.91 & 34.21 & 47.78\\
Matched LoRA & 25.65 & 35.51 & 45.00 & 64.22\\
Standard LoRA & 28.08 & 39.00 & 46.97 & 67.22\\
\bottomrule
\end{tabular*}
\caption{OLMoE accuracy and share of pruning loss recovered (\%). All trained rows use seeds 42, 1001 and 2001, exactly the OLMoE runs in Table~\ref{tab:factors}.}
\label{tab:olmoe-transfer}
\end{table}

\paragraph{Longer training.}
Table~\ref{tab:routerchecks} extends both sampling streams at the original rates. We decode in batches of 32 at every checkpoint. Router truncation falls from 41.33 to 20.72\%. After 4,800 steps strict accuracy is 4.28\% for Router and 24.61\% for Rank-one.

\paragraph{Prefix divergence.}
Router KD reduces top-64 KL on every development question in each original run. With seed 42, full KL on 128 reference solutions falls from 2.357 to 1.978 to 1.865 nats over the three checkpoints. In the last 2,400 steps full KL falls by 0.113 $[0.077,0.148]$ and top-64 KL rises by 0.011 $[-0.018,0.041]$ (10,000 paired question resamples).

\paragraph{Other router controls.}
At 1,200 steps (seed 42), sampling two correct solutions per step from pools of 352, 1,024 and 2,048 gives 2.04\%, 2.35\% and 2.27\% accuracy. Full-vocabulary KL gives 2.98\%. Dividing router logits by 0.5 or 2 during training and decoding changes the initial mixture and gives 0.94 or 7.84\%.

\paragraph{DeepSeekMoE scaling control.}
One learned scale per routed layer improves Router KD by 8.86 holdout points $[6.61,11.13]$ and 10.14 SVAMP points $[3.94,15.90]$. Channel and Rank-one still lead this control on the holdout by 9.43 and 9.90 points across three runs.

\paragraph{Recovery stages with fixed subsets.}
For OptEP \citep{markovicvoronov2026optep} we sequentially fit the retained experts' three matrices to the original branch output with a squared displacement penalty of 0.01. We use 25 Adam steps per Qwen3 layer and 75 per OLMoE layer. With seed 42, development counts of 64/90/91 and 1/1/2 at $(3,10,30)\times10^{-5}$ select the last rate for both. OLMoE solves 13/1,276 holdout questions. On Qwen3, Channel KD outperforms OptEP on SVAMP by 16 net answers, comprising $+19$ on pairs with truncation and $-3$ on completed pairs.

For MoRA \citep{sun2026mora} we split each teacher pool equally for fitting and scoring. For each removed expert we select a retained expert by channel-wise ridge regression with an intercept, penalty $10^{-5}$ and weights given by the removed expert's routing probability. We restore the original router rows for proxies with held-out $R^2>0.4$. Qwen3 scores 6.66\% on GSM8K and 13.13\% on SVAMP. On OLMoE no proxy qualifies (maximum 0.330 over 768 targets).

\subsection{Distillation on general text}
\begin{table*}[t]
\centering\small
\setlength{\tabcolsep}{2pt}
\begin{tabular*}{\textwidth}{@{\extracolsep{\fill}}llrrrrrrrrr@{}}
\toprule
& & \multicolumn{3}{c}{Tuned, new permutations} & \multicolumn{3}{c}{Tuned, seed 42} & \multicolumn{3}{c}{Shared, seed 42}\\
\cmidrule(lr){3-5}\cmidrule(lr){6-8}\cmidrule(l){9-11}
Model & Evaluation & Router & Channel & Rank-one & Router & Channel & Rank-one & Router & Channel & Rank-one\\
\midrule
Qwen3 & WikiText-2 $\downarrow$ & 4.741 & \textbf{4.288} & 4.323 & 4.730 & \textbf{4.294} & 4.312 & 4.893 & 5.436 & \textbf{4.518}\\
 & C4 $\downarrow$ & 4.702 & \textbf{4.207} & 4.237 & 4.700 & \textbf{4.203} & 4.229 & 4.924 & 5.551 & \textbf{4.491}\\
 & HumanEval $\downarrow$ & 3.891 & \textbf{3.377} & 3.453 & 3.855 & 3.375 & \textbf{3.330} & 3.946 & 4.247 & \textbf{3.702}\\
 & MBPP $\downarrow$ & 5.088 & \textbf{4.756} & 4.789 & 5.033 & 4.735 & \textbf{4.716} & 5.147 & 5.434 & \textbf{5.077}\\
 & HellaSwag $\uparrow$ & 33.55 & 37.71 & \textbf{37.94} & 33.66 & 37.59 & \textbf{38.07} & 33.31 & 31.66 & \textbf{35.94}\\
 & PIQA $\uparrow$ & 59.36 & \textbf{63.33} & 62.98 & 59.63 & 63.28 & \textbf{63.38} & 59.25 & 57.40 & \textbf{60.88}\\
 & SQuAD F1 $\uparrow$ & 12.16 & \textbf{23.13} & 21.00 & 12.48 & \textbf{22.42} & 21.90 & 10.53 & 9.37 & \textbf{21.18}\\
\midrule
OLMoE & WikiText-2 $\downarrow$ & 6.610 & 4.721 & \textbf{4.679} & 6.613 & 4.748 & \textbf{4.669} & 7.573 & 9.464 & \textbf{5.317}\\
 & C4 $\downarrow$ & 6.191 & 4.535 & \textbf{4.502} & 6.193 & 4.559 & \textbf{4.505} & 7.151 & 9.133 & \textbf{5.118}\\
 & HumanEval $\downarrow$ & 3.899 & \textbf{2.020} & 2.051 & 3.923 & 2.056 & \textbf{2.051} & 4.781 & 6.045 & \textbf{2.444}\\
 & MBPP $\downarrow$ & 4.594 & 2.647 & \textbf{2.630} & 4.529 & \textbf{2.663} & 2.689 & 5.585 & 6.881 & \textbf{2.965}\\
 & HellaSwag $\uparrow$ & 27.98 & 33.85 & \textbf{34.12} & 28.48 & 33.52 & \textbf{34.13} & 26.30 & 26.66 & \textbf{31.00}\\
 & PIQA $\uparrow$ & 53.62 & 60.80 & \textbf{61.51} & 52.72 & \textbf{61.75} & 61.70 & 54.19 & 51.41 & \textbf{58.76}\\
 & SQuAD F1 $\uparrow$ & 3.10 & 8.79 & \textbf{10.50} & 3.04 & 8.59 & \textbf{10.65} & 2.27 & 0.97 & \textbf{5.82}\\
\bottomrule
\end{tabular*}
\caption{C4 distillation on Qwen3 and OLMoE. The left panel averages runs with seeds 1001 and 2001. The remaining panels use the same permutation (seed 42) at method-specific and shared ($5\times10^{-5}$) learning rates. Lower is better for token negative log likelihood. Higher is better for choice accuracy and SQuAD F1 (\%). Bold marks each panel's best mean.}

\label{tab:transfer}
\end{table*}

\paragraph{Training and selection.}
We truncate documents at 512 tokens. Qwen3 and OLMoE minimize development loss at the highest rate in each grid (seed 42). Grids in units of $10^{-5}$ are $(1,5,30)$ for Router, $(5,300,1000)$ for Channel and $(5,30,100)$ for Rank-one KD. Rank-one directions use the distillation inputs.

\paragraph{Evaluation.}
We score disjoint 512-token blocks of raw WikiText-2 test text \citep{merity2017pointer} and 512 C4 validation documents. For HumanEval and MBPP \citep{chen2021evaluating,austin2021program}, we score 164 and 500 reference programs conditional on their prompts. On HellaSwag and PIQA \citep{zellers2019hellaswag,bisk2020piqa}, we minimize loss per character over options on 10,042 and 1,838 validation items. On 512 SQuAD questions \citep{rajpurkar2016squad}, we allow 32 tokens. For Qwen3 and OLMoE, mean SQuAD exact match is below 0.1\% for each method, so F1 mainly reflects partial overlap. We jointly resample items and the two held-out permutations 10,000 times. For these models all 24 pointwise 95\% CIs for gains over Router KD on likelihood and choice tasks exclude zero (Table~\ref{tab:transfer}).

\begin{table}[t]
\centering\small
\setlength{\tabcolsep}{2pt}
\begin{tabular*}{\columnwidth}{@{\extracolsep{\fill}}llrrr@{}}
\toprule
Corpus & Test & Router & Channel & Rank-one\\
\midrule
\multicolumn{5}{@{}l}{\emph{Qwen3}}\\
Math & Wiki & 5.411 & \textbf{5.181} & 5.453 \\
C4 & Wiki & \textbf{5.857} & 5.899 & 6.033 \\
Math & PIQA & 57.69 & \textbf{59.63} & 59.12 \\
C4 & PIQA & 58.52 & 58.98 & \textbf{61.66} \\
\midrule
\multicolumn{5}{@{}l}{\emph{OLMoE}}\\
Math & Wiki & 8.408 & 6.793 & \textbf{6.333} \\
C4 & Wiki & 9.025 & 7.504 & \textbf{6.626} \\
Math & PIQA & 52.65 & 54.95 & \textbf{56.17} \\
C4 & PIQA & 52.16 & 53.63 & \textbf{56.78} \\
\bottomrule
\end{tabular*}
\caption{Changing the corpus at matched lengths and top-64 supervision. Three-run means for WikiText-2 loss and PIQA accuracy (\%).}
\label{tab:corpus}
\end{table}

\paragraph{Matched corpus control.}
Table~\ref{tab:corpus} replaces each arithmetic solution with a distinct C4 passage of identical input and supervised suffix lengths, preserving the top-64 objective, learning rates and 1,200 training pairs. Rank-one KD retains its PIQA advantage across both corpora and models. On Qwen3, both expert output updates increase WikiText-2 loss relative to Router KD under matched C4 training. The full-vocabulary experiment also changes data volume, steps and tuning.

\paragraph{Arithmetic generation after C4 training.}
On OLMoE, GSM8K accuracy averages 1.31\%, 5.54\% and 6.17\% for Router, Channel and Rank-one KD over the three permutations. Requiring completion reduces these to 0.05\%, 2.43\% and 1.44\%. On Qwen3, the same requirement reduces Rank-one KD accuracy on SVAMP from 68.20\% to 22.76\%. Its responses reach the limit on 74.40\% of trials.

\paragraph{Instruction following.}
Across 541 IFEval prompts \citep{zhou2023ifeval} and C4 permutations from seeds 1001 and 2001, OLMoE Router, Channel and Rank-one KD achieve strict prompt pass rates of 8.60\%, 17.38\% and 15.80\%. Of 1,082 responses per method, 970, 1,070 and 1,076 reach 1,024 tokens. Counts that both pass and finish fall to 10, 1 and 1, respectively.

\paragraph{Mixtral.}
Rates for Router, Channel and Rank-one in units of $10^{-5}$ are $(10,100,10)$ on 260 arithmetic solutions and $(5,300,30)$ on C4. With only the question in one user turn, GSM8K accuracy rises from 49.29\% to 59.95\% after pruning ($+10.66$ points $[7.52,13.79]$). The three arithmetic updates score 52.14\%, 53.58\% and 51.75\%. Channel KD trails pruning by 6.37 points $[3.61,9.17]$. SVAMP scores in teacher, pruned, Router, Channel and Rank-one order are 71.55\%, 73.09\%, 67.40\%, 69.22\% and 67.32\%. All three updates trail pruning alone in every run on both tasks.

After C4 training, both expert output updates lower token loss relative to Router KD on all four datasets. Pointwise CIs exclude zero for C4, WikiText-2 and MBPP. They include zero for HumanEval, both choice tasks and SQuAD F1. The pruned model answers 8,156 of 10,042 HellaSwag items correctly. Router KD differs by $-0.07$ points $[-0.33,0.19]$. On GSM8K, Channel and Rank-one KD gains over Router KD are $+0.27$ $[-2.12,2.66]$ and $-11.01$ $[-15.36,-6.74]$ (seeds 1001 and 2001).

\subsection{Multiple-choice accuracy and option order}
We evaluate arithmetic checkpoints on 1,172 ARC-Challenge test questions \citep{clark2018arc} and 1,221 CommonsenseQA validation questions \citep{talmor2019commonsenseqa}. Each chat template requests one letter. We rank valid single-token letters at the first position, repeat after moving the first option to the end and relabeling, then compare answer content.

\begin{table}[t]
\centering\small
\setlength{\tabcolsep}{4pt}
\begin{tabular}{@{}lrrrr@{}}
\toprule
& \multicolumn{2}{c}{ARC-Challenge} & \multicolumn{2}{c}{CommonsenseQA} \\
\cmidrule(lr){2-3}\cmidrule(l){4-5}
Method & Orig. & Shift & Orig. & Shift \\
\midrule
\multicolumn{5}{@{}l}{Qwen3}\\
Pruning alone & 24.15 & 24.23 & 21.62 & 19.00 \\
Router KD & 23.66 & 27.56 & 21.68 & 19.38 \\
Channel KD & 23.01 & 26.54 & 20.42 & 22.50 \\
Rank-one KD & 24.89 & 27.56 & 21.76 & 23.21 \\
Attention KD & 24.94 & 28.95 & 21.73 & 22.77 \\
Channel recon. & 25.40 & 26.65 & 24.92 & 25.99 \\
\midrule
\multicolumn{5}{@{}l}{OLMoE}\\
Unpruned & 57.00 & 59.04 & 51.84 & 53.64 \\
Pruning alone & 23.46 & 26.02 & 19.66 & 20.48 \\
Router KD & 22.47 & 25.37 & 20.28 & 20.17 \\
Channel KD & 24.83 & 25.26 & 19.98 & 20.48 \\
Rank-one KD & 25.20 & 26.25 & 20.67 & 19.33 \\
Attention KD & 24.12 & 25.80 & 20.80 & 21.95 \\
\bottomrule
\end{tabular}
\caption{Accuracy (\%) under the original and rotated option orders. Recovery results average three runs. Each baseline uses one evaluation. Channel reconstruction and Channel KD train the same scales.}
\label{tab:choice-order}
\end{table}

\paragraph{Option sensitivity.}
Rotating options reverses the ARC ranking of Channel and Router KD for both models (Table~\ref{tab:choice-order}).

Qwen3 Channel KD trails Channel reconstruction on ARC by 2.39 points in the original order and 0.11 after rotation. It retains the same answer content on only 4.15\% of ARC and 4.83\% of CommonsenseQA trials.

%% file: objective_appendix.tex
\section{Analysis of channel scaling}
\label{app:objective}

\subsection{Comparison of training objectives}

Both objectives use the same 107,329 targets from 466 solutions (rates in Table~\ref{tab:dev}).

\begin{table}[t]
\centering\small
\setlength{\tabcolsep}{1.8pt}
\begin{tabular}{@{}lrrr@{}}
\toprule
Rate & KD & Channel recon. & Gain [98.33\% CI]\\
\midrule
0.001 & 76.35 & 55.12 & $+21.23$ [17.74, 24.87]\\
0.003 & 79.08 & 71.57 & $+7.51$ [4.40, 10.54]\\
0.010 & 79.30 & 0.08 & $+79.23$ [76.42, 81.80]\\
\bottomrule
\end{tabular}
\caption{Qwen3 official accuracy (\%) with seed 42. CIs for Channel KD minus Channel reconstruction adjust for three learning rates using paired question resampling.}
\label{tab:rates}
\end{table}

At the selected Channel reconstruction rate (Table~\ref{tab:rates}), KD gains 119 correct answers on pairs with truncation and loses 20 on completed pairs.

Top-64 KL averages 2.006 nats for Channel reconstruction and 0.458 for Channel KD. Corresponding accuracies on the official test are 71.04\% and 79.02\%, and on SVAMP 80.09\% and 88.18\%.

\paragraph{Input substitutions.}
For Table~\ref{tab:crossed}, Channel KD minus Router KD error is $+0.0940$ $[0.0925,0.0955]$ on teacher inputs and $-0.0248$ $[-0.0390,-0.0125]$ on the students' own inputs (97.5\% question CIs). Averaging over substitution orders gives $+0.0807$ for the branch and $-0.1055$ for the input.

\begin{table}[t]
\centering\small
\setlength{\tabcolsep}{3.3pt}
\begin{tabular}{@{}llrrr@{}}
\toprule
Dataset & KD & Last & Repeat & Box\\
\midrule
GSM8K & Router & 74.32 & 73.80 & 77.25\\
holdout & Channel & 80.75 & 80.72 & 84.80\\
\midrule
SVAMP & Router & 80.16 & 79.65 & 81.18\\
 & Channel & 88.18 & 88.04 & 89.28\\
\bottomrule
\end{tabular}
\caption{Accuracy (\%) under last-number extraction, repetition-based truncation and boxed-answer extraction. All rules apply to the same responses from three Qwen3 runs.}
\label{tab:rescore}
\end{table}

\paragraph{Alternative scoring.}
We extract the last number before any string of 32--256 characters repeats three times consecutively. A second rule uses the last complete LaTeX answer box, falling back to the final number if the box supplies none. This raises Channel KD holdout accuracy by 4.05 points. Channel KD leads Router KD by 6.92 points $[4.65,9.23]$ with truncation and 7.55 $[5.51,9.70]$ with box extraction (Table~\ref{tab:rescore}). CIs adjust for three contrasts, two rules and two datasets. Among 3,325 jointly completed official pairs, using the last complete box changes Channel KD minus Channel reconstruction from $-53$ to $+76$ correct answers.

\begin{table}[t]
\centering\small
\setlength{\tabcolsep}{1.8pt}
\begin{tabular*}{\columnwidth}{@{\extracolsep{\fill}}lrrrrr@{}}
\toprule
& \multicolumn{2}{c}{Accuracy (\%)} & \multicolumn{2}{c}{At limit} & Loops\\
\cmidrule(lr){2-3}\cmidrule(lr){4-5}\cmidrule(l){6-6}
Method & 1,024 & 2,048 & 1,024 & 2,048 & 1,024\\
\midrule
Router KD & 72.63 & 72.78 & 109 & 104 & 86\\
Channel recon. & 71.27 & 71.34 & 186 & 185 & 181\\
Channel KD & 79.38 & 79.30 & 25 & 25 & 21\\
\bottomrule
\end{tabular*}
\caption{Two cutoffs on the same 1,319 official GSM8K traces per method (Qwen3, seed 42, batch size 72). The last column counts truncated responses ending in repetition. The official comparison in Table~\ref{tab:stopping} uses batches of 128.}
\label{tab:length}
\end{table}

\paragraph{Extended decoding.}
We count a loop when a response ends with at least three consecutive copies of a 1--128-token block and the copies span at least 48 tokens. At 1,024 tokens, 306/372 truncated Router KD responses end in exact loops, compared with 554/586 for Channel reconstruction and 63/72 for Channel KD. None of the 10,841 terminated responses does. We use generated token IDs before EOS (batch size 72 for seed 42, 128 otherwise). Channel KD gains 354 correct answers over Channel reconstruction on pairs with loops and loses 33 elsewhere. This descriptive partition uses different batches from Table~\ref{tab:stopping}.

At 2,048 tokens with seed 42, Channel KD gains 6.52 points $[3.94,9.02]$ over Router KD and 7.96 $[5.08,10.77]$ over Channel reconstruction (97.5\% paired question CIs, Table~\ref{tab:length}).

\paragraph{Independent evaluation sets.}
Two hash-selected GSM8K sets exclude normalized matches to each other and all other splits. For the first set of 128 questions, we remove calculator annotations and include the end token. We evaluate Equation~\ref{eq:rec} on student states and on fixed teacher states without propagating student outputs, using FP32 with FP64 reductions.

Channel reconstruction raises full-vocabulary negative log likelihood from 1.644 to 4.589 nats relative to Channel KD.

\paragraph{Vocabulary coverage.}
At 11,860 positions in the 128 solutions, pooling tokens outside the teacher's top 64 gives mean KL of 2.118, 0.506 and 0.521 nats for Channel reconstruction, Channel KD and Router KD. Scoring all 151,936 tokens separately gives 2.121, 0.506 and 0.522.

With identical clipping and rate 0.01 for 64 steps in FP32, Channel KD solves 94/128 development problems and Channel reconstruction solves 69.

\subsection{Reversal of selected update directions}

Figure~\ref{fig:reversal} uses the run trained with seed 42 and 10,000 paired question resamples (bootstrap seed 20261227). We reverse the same coordinates across all experts in a layer. Summing the error changes over tokens gives $4r_j^\top d_j$ per coordinate.

We normalize each solution's contribution as above and average over the training solutions. The minimum-error rule reverses coordinates with a negative contribution. The random control reverses the same number per layer. To match the original error, we sample half the coordinates at random and greedily add or remove coordinates to minimize the absolute sum of selected contributions.

\begin{table}[t]
\centering
\small
\setlength{\tabcolsep}{1.8pt}
\begin{tabular}{@{}lrrrr@{}}
\toprule
Update & Fixed & Own & Acc. & Trunc. \\
\midrule
Channel KD & .5974 & .9710 & 79.30 & 1.67 \\
Matched error & .5967 & 1.1537 & 4.78 & 97.80 \\
Minimum error & .5354 & 1.0658 & 6.60 & 90.67 \\
Random reversal & .5997 & 1.1217 & 7.66 & 89.69 \\
Bounded fit & .3559 & .7232 & 24.56 & 81.96 \\
\bottomrule
\end{tabular}
\caption{Qwen3, seed 42. Fixed and Own measure branch error on the 128 reference solutions using teacher and student inputs, respectively. Accuracy and the share reaching 1,024 new tokens are percentages on the 1,319 official GSM8K test questions.}
\label{tab:sign-interventions}
\end{table}

Unit scales preserve all 768 matrices bitwise. With seed 42, reversal flips 49.95\% of coordinates and preserves each layer's update norm within one part per million. We also fit scales by least squares on teacher inputs, bounding the update norm by that of Channel KD in each layer (Table~\ref{tab:sign-interventions}).

\paragraph{Sign reversals across runs.}
Across three runs, mean fixed-input error changes by $-0.0006$ $[-0.0007,-0.0004]$ on the 128 solutions. Error on student states rises by 0.1818 $[0.1668,0.1982]$ and next-token KL by 0.4229 nats $[0.3780,0.4694]$. Relative to reversing the same number of random signs per layer, minimizing error reduces fixed-input error by 0.0636 but increases KL by 0.0430 nats $[0.0241,0.0614]$. CIs adjust for three contrasts. Free generation in Table~\ref{tab:sign-interventions} uses seed 42.

\subsection{Conditioning on the final equation}

A separate GSM8K set contains 256 questions, 64 per arithmetic operation. The final calculation combines two positive integers to produce the reference answer, which must be absent from the question and preceding lines. We use the first run and score only newly generated text. With the question alone, Channel KD and Router KD solve 80.08\% and 73.05\%. Supplying the reference lines before the last calculation raises these to 88.28\% and 81.25\%. Adding the correct equation through the equals sign yields 94.92\% and 93.36\%. The gap changes by $-5.47$ points relative to the question alone (97.5\% paired CI $[-11.72,0.78]$). This intervention changes both the information and the format of the prompt.

\paragraph{Token-level evaluation.}
Given the equation through the equals sign and a space, we require the most probable token under each reference prefix to match the next digit. Channel KD and Router KD match every digit on 254 and 252 questions. Summing probabilities over 22 operator spellings (spacing, Unicode and LaTeX variants), the models select the reference operation on 239 and 242 questions, respectively.

%% file: routing_appendix.tex
\section{A fixed-input bound on rerouting}
\label{app:routing}

\subsection{A separate 32-expert control}
\label{app:geometry-data}
We use Qwen3's 32-expert Sum subset (Table~\ref{tab:subsets}) and all 512 teacher solutions, including errors and truncations. We train 3,145,728 coefficients for 1,200 steps at $10^{-4}$ with one example per device. The three runs use seed pairs $(42,43)$, $(1,2)$ and $(2,3)$ for their two solution streams. The last two runs share the stream seeded with 2.

\begin{table}[t]
\centering\small
\setlength{\tabcolsep}{3pt}
\begin{tabular}{@{}lrrrr@{}}
\toprule
Method & Seed 42 & Seed 1 & Seed 2 & Mean (\%)\\
\midrule
Router KD & 1,108 & 1,139 & 1,113 & 87.77\\
Rank-one KD & 1,113 & 1,119 & 1,112 & 87.36\\
Random direction & 1,127 & 1,121 & 1,122 & 88.04\\
Attention KD & 1,126 & 1,118 & 1,124 & 87.98\\
\bottomrule
\end{tabular}
\caption{Correct responses on 1,276 GSM8K holdout questions. Pruning alone yields 1,106.}
\label{tab:matched-budget}
\end{table}

Relative to Router KD (Table~\ref{tab:matched-budget}), Rank-one KD gives $-0.42$ points $[-1.44,0.57]$. Replacing the leading direction with an independent normalized Gaussian vector per expert gives $+0.26$ $[-1.15,1.72]$. Attention KD with 32 orthonormal directions gives $+0.21$ $[-1.20,1.62]$. The last two CIs resample questions with a Bonferroni adjustment for 12 comparisons.

\subsection{Geometric bound on routing error}
At the final prompt position, we relax Qwen3's normalized top-eight routing to any mixture of retained experts, independently for each input. For teacher output $t$, retained outputs $e_i$ and $a(p)=\sum_i p_i e_i$, the minimum squared error over the probability simplex $\mathcal P$ is
\begin{equation}
 E_{\rm mix}=\min_{p\in\mathcal{P}}\norm{a(p)-t}^2 .
\end{equation}
For any feasible $p$, the tangent plane of the squared error at $a=a(p)$ gives a lower bound
\begin{equation}
 B_{\rm mix}=\max\{0,\norm{t}^2-\norm{a}^2+2\min_i e_i^\top(a-t)\}.
\end{equation}
The linear minimum occurs at a simplex vertex. Projected gradient steps and active-set refinement give feasible errors within $10^{-7}\norm{t}^2$ of $B_{\rm mix}$ on every input. Rank-one updates add $\sum_i w_i^\prime u_i(v_i^\top h_i)$ and can move the output outside the original convex hull.

\begin{table}[t]
\centering\small
\setlength{\tabcolsep}{4pt}
\begin{tabular}{@{}lrrr@{}}
\toprule
Layer index & 8 & 24 & 40 \\
\midrule
Share of initial error & 1.77 & 3.31 & 94.93 \\
Minimum remaining & 65.15 & 55.07 & 74.21 \\
\midrule
Pruning alone & 111.81 & 15.25 & 33.88 \\
Rerouting error bound & 72.84 & 8.40 & 25.14 \\
Router KD & 119.40 & 21.41 & 50.68 \\
Rank-one KD & 111.78 & 15.26 & 33.97 \\
Local rank-one fit & 11.57 & 1.34 & 9.65 \\
\bottomrule
\end{tabular}
\caption{Fixed teacher inputs on 1,276 GSM8K prompts (32 experts, first run). The first two rows give each layer's share of total error and the fraction that optimal routing cannot remove. Remaining rows divide squared error by teacher output energy per layer. All values are percentages.}
\label{tab:local-ceiling}
\end{table}

\paragraph{Residual error under optimal rerouting.}
At layers 8, 24 and 40 (zero-based), we compare branch outputs before residual addition at identical teacher inputs. Summing $B_{\rm mix}$ over layers and prompts gives 73.42\% $[73.15,73.70]$ of the initial squared error, which is concentrated in layer 40 (Table~\ref{tab:local-ceiling}).

\paragraph{Distillation and local least-squares fitting.}
Rank-one KD has error above $B_{\rm mix}$ on all 3,828 prompt--layer pairs. We separately regress branch residuals on $w'_i v_i^\top h_i$ at the final prompt position of 466 correct, complete training solutions. The ridge penalty is $10^{-3}$ times the mean Gram diagonal. After folding the fitted $u_i$ into half-precision weights, error falls below $B_{\rm mix}$ by more than $10^{-7}\norm{t}^2$ on 3,816 pairs.

\begin{table}[t]
\centering\small
\setlength{\tabcolsep}{3pt}
\begin{tabular}{@{}lrrrrr@{}}
\toprule
& \multicolumn{3}{c}{Layer error (\%)} & Below & Correct\\
\cmidrule(lr){2-4}
Fraction & 8 & 24 & 40 & bound & of 1,276\\
\midrule
0\% & 111.81 & 15.25 & 33.88 & 0 & 1,106\\
10\% & 92.57 & 12.64 & 29.27 & 5 & 1,103\\
25\% & 67.56 & 9.23 & 23.26 & 2,456 & 1,098\\
50\% & 36.10 & 4.91 & 15.68 & 3,775 & 1,096\\
100\% & 11.57 & 1.34 & 9.65 & 3,816 & 1,085\\
\bottomrule
\end{tabular}
\caption{Scaling one local fit. Layer errors follow Table~\ref{tab:local-ceiling}. Counts report pairs below the lower bound on rerouting error (of 3,828) and correct answers under free generation.}
\label{tab:strength}
\end{table}

\paragraph{Correction magnitude.}
Larger corrections reduce all three errors (Table~\ref{tab:strength}). The full update corrects 36 answers and introduces 57 errors, lowering accuracy from 86.68\% to 85.03\% ($-1.65$ points, pointwise CI $[-3.13,-0.16]$). The Bonferroni CI over four nonzero magnitudes is $[-3.45,0.24]$.

%% file: tangent_appendix.tex
\section{Accessible directions under parameter sharing}
\label{app:tangent}

\subsection{A first-order comparison}

At initialization, stack $N$ positions (including prompts) across $L$ layers. Holding inputs and expert indices fixed, the Jacobian $J_M$ maps parameter changes for method $M$ to direct changes in routed sums or attention outputs. The loss gradient $G_M$ includes all downstream layers.

\paragraph{Proposition.}
Write $\mathcal S_M=\operatorname{im}J_M$ and let $\Pi_M$ denote orthogonal projection onto this space. Under $\norm{J_M\delta}_F\le\epsilon$, the largest decrease in the linearized loss is $\epsilon a_M$, where
\[
 a_M=\norm{\Pi_M G_M}_F .
\]
The chain rule gives $\mathrm d\mathcal L=\langle G_M,J_M\delta\rangle_F$. Projecting $G_M$ preserves this inner product. Cauchy--Schwarz gives the bound, attained by choosing $J_M\delta$ of norm $\epsilon$ opposite to $\Pi_M G_M$ for a nonzero projection. Otherwise the derivative vanishes.

\paragraph{Routing upper bound.}
For one input, $\mathrm dy=\sum_{i\in S}e_i\,\mathrm dw_i$. In Qwen3, $\sum_{i\in S}\mathrm dw_i=0$, so fixing $b\in S$ restricts changes to the span of $e_i-e_b$ for $i\ne b$ in $S$. In OLMoE the selected mass can vary, so we use the span of the eight $e_i$. Allowing independent coefficients at each position gives a space $\mathcal R\supseteq\mathcal S_{\rm Router}$. Its dimension is at most $LNr$, with $r=7$ or $8$, respectively. Hence
\[
 a_{\rm Router}\le a_{\mathcal R}
   =\norm{\Pi_{\mathcal R} G_{\rm Router}}_F .
\]
The sufficient condition $a_M>a_{\mathcal R}$ compares a shared output update to this more flexible router.

\paragraph{Output updates.}
Suppress the layer index. Set $w_{ti}=0$ for inactive experts and let $z_t$ be the input to the attention output projection. For each output coordinate $j$, the vector of direct changes across positions lies in the column space of an $N\times m$ matrix with entries
\[
\begin{aligned}
 A^{\rm ch}_{j}[t,i]&=w_{ti} e_i(x_t)_j,\\
 A^{\rm rank}[t,i]&=w_{ti} v_i^\top h_i(x_t),\\
 A^{\rm att}[t,i]&=(V^\top z_t)_i .
\end{aligned}
\]
Each column coefficient is shared across positions. Different coordinates and layers have independent coefficients. Projecting each gradient column onto the corresponding column space therefore gives the joint projection. If all matrices have rank $m$, the output space has dimension $Lmd$, exceeding $LNr$ whenever $N<md/r$. Dimension alone gives no ordering for a particular gradient.

\begin{table}[t]
\centering\small
\setlength{\tabcolsep}{4pt}
\begin{tabular}{@{}lrrrr@{}}
\toprule
& \multicolumn{2}{c}{Qwen3} & \multicolumn{2}{c}{OLMoE}\\
\cmidrule(lr){2-3}\cmidrule(l){4-5}
Update & $\rho$ (\%) & $a/a_{\mathcal R}$ & $\rho$ (\%) & $a/a_{\mathcal R}$\\
\midrule
Relaxed router & 0.55 & 1.00 & 0.45 & 1.00\\
Channel & 2.57 & 2.15 & 2.19 & 2.18\\
Rank-one & 3.36 & 2.52 & 2.02 & 2.11\\
Attention & 3.85 & 3.06 & 2.55 & 3.09\\
\bottomrule
\end{tabular}
\caption{Medians over 12 two-solution batches per model at initialization. The fraction $\rho$ uses the gradient at each method's own branch. The ratios compare attainable first-order decreases at equal activation radius within each batch before taking medians.}
\label{tab:tangent}
\end{table}

\subsection{Gradient measurements at 16 experts}

We reset the pruned model for each of the first four batches per run, retaining training bases and targets. Gradients use FP32. FP64 projections retain singular values above $10^{-6}$ of the maximum. Output designs have rank 16. Batch lengths (390--857 positions for Qwen3, 357--869 for OLMoE) fall below $md/r$. For ties at the cutoff (one initial Qwen3 position), we differentiate the observed selection and allow routing all $d$ directions.

\paragraph{Dimension and alignment.}
Let $D_M$ be the dimension of the space being evaluated. Its share of the squared gradient norm is
\[
 \rho_M=\frac{a_M^2}{\norm{G_M}_F^2}
        =\frac{D_M}{LNd}
         \underbrace{\frac{a_M^2/D_M}{\norm{G_M}_F^2/(LNd)}}_{\eta_M}.
\]
The first factor is the expected share for isotropic gradients. The second measures gradient energy per direction relative to the overall average. For nonzero projections, $\rho_M>\rho_{\mathcal R}$ iff $D_M/D_{\mathcal R}>\eta_{\mathcal R}/\eta_M$. Attention has a distinct gradient, so we also compare $a_M$.

Median dimension ratios are 9.04 (Qwen3) and 7.01 (OLMoE). The relaxed router has higher $\eta$ in 69 of 72 comparisons. The three output updates exceed both $\rho_{\mathcal R}$ and $a_{\mathcal R}$ on every batch (Table~\ref{tab:tangent}). Dropping any one layer leaves $a_M/a_{\mathcal R}>1.11$.

\begin{table}[t]
\centering\small
\setlength{\tabcolsep}{3.5pt}
\begin{tabular}{@{}lrrrr@{}}
\toprule
Layer index & 8 & 24 & 40 & Pooled\\
\midrule
Initial residual & 65.09 & 30.93 & 64.63 & 63.88\\
Router KD & 0.00 & 0.00 & 0.00 & 0.00\\
Channel KD & 97.92 & 94.43 & 98.86 & 98.46\\
Rank-one KD & 99.25 & 98.63 & 99.29 & 99.23\\
\bottomrule
\end{tabular}
\caption{Squared norm outside the Qwen3 expert difference span (\%). We pool squared norms over questions and runs for changes from the pruned branch to the teacher (first row) or trained student.}

\label{tab:learned-span}
\end{table}

\subsection{Directions used after training}

At fixed Qwen3 inputs both weight vectors sum to one. Even with expert switches, the branch changes by $\sum_{i=1}^{15}(w'_i-w_i)(e_i-e_{16})$.

Before merging updates into $W_i$, we project changes at the teacher's final prompt position onto this span for 1,276 questions and three runs (Table~\ref{tab:learned-span}). Rerouting cannot reach 63.88\% of the squared residual. An isotropic vector has expected outside share $1-15/2048=99.27\%$, so the size of this component alone does not establish alignment with the teacher residual.

Layer 40 contributes 97.15\% of initial squared error. Router KD reduces pooled error by 16.47\%. Channel and Rank-one KD raise it by 10.12\% and 1.66\% yet answer more questions correctly.

\paragraph{Finite perturbations.}
We scale the initial Adam step's $J_M\delta_M$ (unit gradient clipping, $\epsilon=10^{-8}$) to 0.1\% or 1\% of the batch's routed output norm. We inject the changes at their layers and recompute KL with dynamic routing. At 1\%, median KL reductions for Router, Channel and Rank-one KD are 0.121, 0.482 and 0.379 nats on Qwen3 and 0.418, 1.805 and 1.275 on OLMoE.

\paragraph{Training trajectories.}
At steps 300, 600 and 1,200 we retest the first four batches of each seed-42 run. Channel, Rank-one and Attention KD exceed the relaxed router bound on all 72 comparisons, by factors of at least 1.56 on Qwen3 and 1.63 on OLMoE.